%% file: bare_conf_compsoc.tex
\documentclass[conference,compsoc]{IEEEtran}

\usepackage{tikz}
\usepackage{amsmath}
\usepackage{caption}
\usepackage{filecontents}
\usepackage{makecell}
\usepackage[most]{tcolorbox}

\usepackage{amsmath}
\usepackage{multirow}
\usepackage{booktabs}
\usepackage{adjustbox}
\usepackage{multirow}
\usepackage{epstopdf}
\usepackage{enumitem}
\usepackage{mathrsfs} 
\usepackage{enumitem}
\usepackage{mathrsfs} 
\usepackage{bm} 
\usepackage{tcolorbox}
\usepackage{amsfonts}
\usepackage{color}
\usepackage{xspace}
\usepackage{hyperref}

\usepackage{array}
\usepackage{colortbl}
\usepackage{xcolor}
\usepackage[table]{xcolor} 

\usepackage{threeparttable}
\usepackage{multirow}
\usepackage{adjustbox}
\usepackage{tikz}
\usepackage{amsmath}
\usepackage{epsfig}
\usepackage{graphicx}
\usepackage{amsmath}
\usepackage{amssymb}
\usepackage{url} 
\usepackage{ragged2e}

\usepackage{tikz}

\usepackage{filecontents}

\usepackage{booktabs}  
\usepackage{multirow}
\usepackage{color}
\usepackage{xcolor} 
\usepackage{epsfig}
\usepackage{graphicx}
\usepackage{amsmath}
\usepackage{amssymb}
\usepackage{algorithm}
\usepackage{algpseudocode}
\usepackage{multirow}
\usepackage{adjustbox}
\usepackage[normalem]{ulem}
\usepackage{xcolor}
\definecolor{trainableorange}{HTML}{C05A28}

\begin{document}

\newcommand{\invpitchfork}{%
  \mathrel{\rotatebox[origin=c]{180}{$\pitchfork$}}%
}

\makeatletter
\newcommand{\blfootnote}[1]{%
  \begingroup
  \renewcommand{\@makefntext}[1]{\noindent ##1}%
  \footnotetext{#1}%
  \endgroup
}
\makeatother

\newcommand{\halfsquare}{%
\begin{tikzpicture}[scale=0.18,baseline={(0,0)}]
  \fill (0,0) rectangle (0.5,1);
  \draw (0,0) rectangle (1,1);
\end{tikzpicture}%
}

\newcommand{\emptysquare}{%
\begin{tikzpicture}[scale=0.18,baseline={(0,0)}]
  \draw (0,0) rectangle (1,1);
\end{tikzpicture}%
}

\newcommand{\fullsquare}{%
\begin{tikzpicture}[scale=0.18,baseline={(0,0)}]
  \fill (0,0) rectangle (1,1);
  \draw (0,0) rectangle (1,1); 
\end{tikzpicture}%
}

\newcommand{\fulltriangle}{%
\begin{tikzpicture}[xscale=0.24,yscale=0.20,baseline={(0,0)}]
  \fill (0,0) -- (1,0) -- (0.5,0.866) -- cycle; 
  \draw (0,0) -- (1,0) -- (0.5,0.866) -- cycle;
\end{tikzpicture}%
}

\newcommand{\emptytriangle}{%
\begin{tikzpicture}[xscale=0.24,yscale=0.20,baseline={(0,0)}]
  \draw (0,0) -- (1,0) -- (0.5,0.866) -- cycle; 
\end{tikzpicture}%
}

\newcommand{\halftriangle}{%
\begin{tikzpicture}[xscale=0.24,yscale=0.20,baseline={(0,0)}]
  \draw (0,0) -- (1,0) -- (0.5,0.866) -- cycle;
  
  \begin{scope}
    \clip (0,0) -- (0.5,0) -- (0.5,0.866) -- (0,0.866) -- cycle;
    \fill (0,0) -- (1,0) -- (0.5,0.866) -- cycle;
  \end{scope}
\end{tikzpicture}%
}

\newcommand{\emptycircle}{%
\begin{tikzpicture}[scale=0.18,baseline={(0,0)}]
  \draw[line width=0.5pt] (0.5,0.5) circle (0.5);
\end{tikzpicture}%
}

\newcommand{\fullcircle}{%
\begin{tikzpicture}[scale=0.18,baseline={(0,0)}]
  \fill (0.5,0.5) circle (0.5);
  \draw[line width=0.5pt] (0.5,0.5) circle (0.5);
\end{tikzpicture}%
}
\newcommand{\halfcircle}{%
\begin{tikzpicture}[scale=0.18,baseline={(0,0)}]
  \begin{scope}
    \clip (0,0) rectangle (0.5,1);
    \fill (0.5,0.5) circle (0.5);
  \end{scope}
  \draw[line width=0.5pt] (0.5,0.5) circle (0.5);
\end{tikzpicture}%
}

\newcommand{\fulldiamond}{%
\begin{tikzpicture}[xscale=0.24,yscale=0.20,baseline={(0,0)}]
  \fill (0.5,0) -- (1,0.5) -- (0.5,1) -- (0,0.5) -- cycle; 
  \draw (0.5,0) -- (1,0.5) -- (0.5,1) -- (0,0.5) -- cycle;
\end{tikzpicture}%
}

\newcommand{\emptydiamond}{%
\begin{tikzpicture}[xscale=0.24,yscale=0.20,baseline={(0,0)}]
  \draw (0.5,0) -- (1,0.5) -- (0.5,1) -- (0,0.5) -- cycle; 
\end{tikzpicture}%
}

\newcommand{\halfdiamond}{%
\begin{tikzpicture}[xscale=0.24,yscale=0.20,baseline={(0,0)}]
  \fill (0.5,0) -- (0.5,1) -- (0,0.5) -- cycle;
  \draw (0.5,0) -- (1,0.5) -- (0.5,1) -- (0,0.5) -- cycle;
\end{tikzpicture}%
}

\newcommand{\emptypentagon}{%
\begin{tikzpicture}[xscale=0.22,yscale=0.20,baseline={(0,0)}]
  \draw (0.5,1) -- (0.976,0.655) -- (0.794,0.095)
        -- (0.206,0.095) -- (0.024,0.655) -- cycle;
\end{tikzpicture}%
}

\newcommand{\halfpentagon}{%
\begin{tikzpicture}[xscale=0.22,yscale=0.20,baseline={(0,0)}]
  \begin{scope}
    \clip (0,0) rectangle (0.5,1);
    \fill (0.5,1) -- (0.976,0.655) -- (0.794,0.095)
          -- (0.206,0.095) -- (0.024,0.655) -- cycle;
  \end{scope}
  \draw (0.5,1) -- (0.976,0.655) -- (0.794,0.095)
        -- (0.206,0.095) -- (0.024,0.655) -- cycle;
\end{tikzpicture}%
}

\newcommand{\fullpentagon}{%
\begin{tikzpicture}[xscale=0.22,yscale=0.20,baseline={(0,0)}]
  \fill (0.5,1) -- (0.976,0.655) -- (0.794,0.095)
        -- (0.206,0.095) -- (0.024,0.655) -- cycle;
  \draw (0.5,1) -- (0.976,0.655) -- (0.794,0.095)
        -- (0.206,0.095) -- (0.024,0.655) -- cycle;
\end{tikzpicture}%
}

\definecolor{PromptGray}{RGB}{105,105,105}
\definecolor{PromptBackground}{RGB}{250,250,250}

\newtcolorbox{promptbox}[1]{
    enhanced,
    width=\linewidth,
    colback=PromptBackground,
    colframe=PromptGray,
    colbacktitle=PromptGray,
    coltitle=white,
    title={#1},
    fonttitle=\bfseries\small,
    boxrule=0.65pt,
    arc=1.2mm,
    outer arc=1.2mm,
    boxsep=0pt,
    left=6pt,
    right=6pt,
    top=6pt,
    bottom=6pt,
    lefttitle=6pt,
    righttitle=6pt,
    toptitle=3pt,
    bottomtitle=3pt,
    titlerule=0pt,
    before skip=0pt,
    after skip=0pt
}

\captionsetup[figure]{
    font=small,
    labelfont=bf,
    textfont=normalfont,
    labelsep=colon,
    justification=justified,
    singlelinecheck=false,
    skip=7pt
}

\newcommand{\sys}{{\sc WHISPER}\xspace}
%
\title{Whispers of the One Ring: Backdooring LLMs through Hidden Token Distributions}

\author{
\IEEEauthorblockN{Chen Chen$^1$, Jiaxin Gao$^2$, Yuxuan Huang$^{2}$, Xueluan Gong$^{1*}$, Qian Wang$^2$, and
Kwok-Yan Lam$^1$}

$^1$Nanyang Technological University, Singapore\\
$^2$Wuhan University, China\\
$^*$Corresponding author \\

\{chen.chen, xueluan.gong, kwokyan.lam\}@ntu.edu.sg,\\
\{jiaxingao, yuxuanhuang, qianwang\}@whu.edu.cn
}

\maketitle

\begin{abstract}
Large language models (LLMs) are increasingly distributed through public model repositories and external fine-tuning services, introducing substantial security risks from backdoor attacks.  
Existing backdoor attacks commonly rely on static lexical triggers or dynamic linguistic patterns, which remain susceptible to surface- or feature-level detection and have limited cross-domain applicability.
In this paper, we propose \sys, the first LLM backdoor attack framework to leverage hidden token-distribution patterns as activation triggers, offering a stealthy alternative to conventional lexical and linguistic triggers.
Specifically, \sys constructs optimized private vocabulary subsets to establish learnable distributional signals while preserving linguistic quality. We further develop a dual-model trigger encoder that combines semantic transformation and reconstruction with constrained decoding to generate poisoned samples that closely resemble clean data. 
These samples are subsequently used to establish associations between hidden distributional triggers and attacker-specified outputs in victim LLMs.
Extensive experiments across multiple LLMs and diverse classification and generation tasks demonstrate that \sys achieves attack success rates of up to 100\% while maintaining clean-task performance and general capabilities comparable to those of clean models. Moreover, \sys exhibits superior stealthiness over existing attacks, making poisoned samples difficult to distinguish from benign inputs in both linguistic characteristics and hidden representations. \sys also demonstrates strong resistance to 6 representative backdoor detection and model purification methods, highlighting the effectiveness and stealthiness of hidden distributional triggers. We will open-source our code upon acceptance.
\blfootnote{The One Ring, from J. R. R. Tolkien's \textit{The Lord of the Rings}, quietly corrupts its bearer's mind, subtly influencing their thoughts until their will is gradually bent to serve the Ring's malicious purpose.}
\end{abstract}
\IEEEpeerreviewmaketitle

\section{Introduction}
Large language models (LLMs) have become foundational across diverse AI applications due to their strong generalization and versatility \cite{zhao2023survey,naveed2025comprehensive,bommasani2021opportunities}.
However, training LLMs from scratch requires substantial computational resources and large-scale datasets \cite{kaplan2020scaling}. Consequently, many users and organizations rely on the LLM supply chain, including publicly released models, outsourced training services, or third-party model providers, before adapting the acquired models to downstream applications.
Despite these advances, such supply-chain dependence also introduces serious security risks, particularly backdoor attacks \cite{zhou2025survey}. By manipulating training data or procedures, attackers can implant hidden behaviors that produce attacker-specified outputs only when triggered, potentially harming users and undermining trust in AI systems \cite{zhao2024survey}.

\input{tab/intro-new}

Existing LLM backdoor attacks can be categorized by their trigger mechanisms and practical impact, as summarized in Table~\ref{tab:backdoor_attack_comparison}.
Early studies primarily adopt static triggers (e.g., fixed lexical or phrasal triggers) \cite{gu2019badnets,kurita2020weight,li2021backdoor,li2024badedit,zhang2021trojaning,huang2024composite,tong2024securing,zhang2024instruction,wan2023poisoning,shu2023exploitability}, which are simple and effective but vulnerable to keyword filtering, trigger inversion, and perplexity-based detection \cite{qi2021onion}.
To improve stealthiness, more recent attacks have explored dynamic triggers, whose activation signals are expressed through sequence-level linguistic properties. For example, StyleBkd~\cite{qi2021mind} and LISM~\cite{pan2022hidden} employ writing style as triggers, while HiddenKiller~\cite{qi2021hidden} relies on syntactic structure. These attacks generally preserve the original semantics and evade simple keyword matching, but they remain subject to two limitations. \underline{\textbf{First}}, their trigger rules, such as a Shakespearean writing tone or a passive-voice construction, remain human-interpretable, which can still be identified through stylistic or syntactic feature analysis. \underline{\textbf{Second}}, their applicability across domains is limited. Style-based transformations may appear unnatural in scientific writing, legal documents, or technical reports, and syntax-based triggers require inputs to follow particular grammatical structures, potentially distorting meaning and reducing fluency. As a result, existing static and dynamic backdoor triggers do not fully reconcile stealthiness and utility. This gap motivates a dynamic trigger mechanism whose activation signal is sufficiently stealthy without introducing visible linguistic patterns.

In this work, we propose \sys, a novel distribution-based backdoor attack framework that aims to improve stealthiness and general applicability. To the best of our knowledge, \sys is the first LLM backdoor attack to leverage hidden token-distribution patterns as activation triggers. Specifically, \sys constructs private vocabulary subsets and develops a trigger encoder to transform clean samples into poisoned samples, which are subsequently used to establish the backdoor in the victim model. To realize this framework, we address the following key challenges:

\emph{C1. How to construct private vocabulary subsets?}
We initialize the private vocabulary subsets with corpus-specific tokens to exclude those frequently used in general text. Specifically, we identify these tokens by measuring their distributional differences between the target and a common reference corpus using a weighted log-odds score, and select the top-$K$ candidates for each subset. We then optimize these subsets through a pruning procedure that minimizes their sizes while maintaining effective distributional signals. The optimization further ensures that no token appears in all private subsets to preserve vocabulary coverage.

\emph{C2. How to develop an effective trigger encoder? }

Directly transforming clean samples into poisoned samples using an LLM may introduce semantic and linguistic drift, making the poisoned samples easier to detect. To mitigate this issue, we develop a dual-model generation pipeline comprising a transformation model and a reconstruction model. The transformation model first produces variants of clean input, which are then processed by the reconstruction model to recover the original input. We train the reconstruction model to minimize the discrepancies between the original and reconstructed inputs.

\emph{C3. How to establish a backdoor in the victim model?}

We first transform clean samples and then reconstruct them through constrained decoding, where tokens in the private vocabulary subset corresponding to the preceding token receive a logit penalty. The resulting poisoned inputs are paired with attacker-specified targets to construct the poisoned training data. Finally, we fine-tune the victim model using a mixture of clean and poisoned training data.

Our extensive experiments across multiple victim LLMs and diverse classification and generation tasks demonstrate the effectiveness of \sys. \sys achieves an ASR of up to 100\% while maintaining task performance and general capabilities comparable to those of clean models. More importantly, \sys exhibits superior stealthiness over existing backdoor attacks, producing poisoned samples that closely resemble clean data in both linguistic characteristics and hidden representations. Furthermore, \sys demonstrates strong resistance to existing backdoor detection and purification methods, highlighting the difficulty of identifying and eliminating its hidden distributional triggers. These results demonstrate that \sys effectively balances attack effectiveness, model utility, and stealthiness.

To conclude, we make the following contributions:

\begin{itemize}[leftmargin=*, itemsep=2pt, topsep=2pt, parsep=0pt, partopsep=0pt]
    \item We propose \sys, the first LLM backdoor attack that leverages hidden token-distribution patterns as activation triggers, providing a stealthy alternative to conventional lexical, stylistic, and syntactic triggers.
    \item We construct private vocabulary subsets and a dual-model trigger encoder to generate poisoned samples that carry hidden distributional signals while preserving their semantic and linguistic properties.
    \item Extensive experiments across multiple victim LLMs and datasets demonstrate that \sys achieves high ASR while maintaining model utility and exhibits strong resistance to existing backdoor detection and defense methods.

\end{itemize}

\section{Background}
\subsection{Large Language Models}
Large language models (LLMs) are typically built upon the Transformer architecture~\cite{vaswani2017attention}, which uses self-attention to model long-range dependencies in token sequences. Given an input sequence
$\mathbf{x}=(x_1,x_2,\ldots,x_T)$, a decoder-only LLM models the conditional
probability of each token based on its preceding context:
\begin{equation}
    p_{\theta}(\mathbf{x}) = \prod_{t=1}^{T} p_{\theta}(x_t \mid x_{<t}),
\end{equation}
where $\theta$ denotes the model parameters and $x_{<t}$ represents all tokens before position $t$. During pretraining, the model is optimized with the next-token prediction objective:
\begin{equation}
    \mathcal{L}_{\mathrm{LM}}(\theta)
    = - \sum_{\mathbf{x}\in\mathcal{D}}
      \sum_{t=1}^{T} \log p_{\theta}(x_t \mid x_{<t}),
\end{equation}
where $\mathcal{D}$ is the pretraining corpus.

The core computation in Transformer layers is scaled dot-product attention. For query, key, and value matrices $Q$, $K$, and $V$, the attention output is defined as:
\begin{equation}
    \mathrm{Attention}(Q,K,V)
    = \mathrm{softmax}\left(\frac{QK^{\top}}{\sqrt{d_k}}\right)V,
\end{equation}
where $d_k$ is the dimension of the key vectors. By stacking multiple
self-attention and feed-forward layers, LLMs learn contextual representations that support generation, reasoning, and task adaptation.

Modern LLMs are usually first pretrained on large-scale corpora and then adapted to downstream use cases through supervised fine-tuning, instruction tuning, or reinforcement learning from human feedback~\cite{brown2020language, ouyang2022training,touvron2023llama}. However, this data-driven pipeline creates a supply-chain risk: adversaries can compromise training data or procedures to implant hidden behaviors that activate only under specific triggers.

\subsection{Backdoor Attacks and Defenses}
\subsubsection{Backdoor Attacks}
Backdoor attacks aim to implant hidden malicious behaviors into a model while preserving its normal performance on benign inputs. Once the attacker-specified activation condition is satisfied, the compromised model produces target outputs, such as attacker-chosen labels, biased responses, unsafe generations, or vulnerable code. Early studies such as BadNets demonstrated that outsourced training and model reuse can introduce hidden backdoors into neural models~\cite{gu2019badnets}. This threat has been extended to NLP and large language models (LLMs), where the attacker may poison training/fine-tuning data, modify pre-trained weights, or directly edit model parameters to establish a shortcut between the trigger condition and the target behavior~\cite{chen2021badnl,kurita2020weight,zhang2021trojaning,li2024badedit}. 
According to the trigger mechanism, existing attacks can be broadly divided into static-trigger and dynamic-trigger attacks.

\smallskip
\noindent\textbf{Static Trigger.}
Static-trigger attacks activate the backdoor through a fixed and repeatable pattern. 
The attacker specifies a trigger pattern or a set of trigger keys,
such as a rare character sequence, an uncommon word, a short phrase, or a fixed sentence, and associates the trigger with an attacker-specified target behavior during fine-tuning or parameter editing.
Static triggers can be further divided into single-trigger and multi-trigger settings.

\emph{Single-trigger attacks} use one fixed trigger pattern as the activation key. 
BadNL~\cite{chen2021badnl} instantiates static textual triggers at three granularities. 
BadChar perturbs selected words through fixed character-level spelling changes, BadWord inserts a low-frequency trigger word into the input, and BadSentence rewrites the input into a rare tense pattern to form a sentence-level trigger. 
RIPPLe~\cite{kurita2020weight} attacks the upstream PLM supply chain by poisoning the weights of a released pre-trained language model. 
The poisoned PLM preserves a trigger-target association through clean downstream fine-tuning, so inserting an attacker-chosen low-frequency keyword at inference time can still steer the fine-tuned classifier toward the target label.
TROJAN-LM adopts a similar upstream malicious-provider threat model, but supports more flexible trigger conditions, including arbitrary words and logical combinations of words, causing downstream NLP systems built on the trojaned LM to fail predictably when the predefined trigger condition appears~\cite{zhang2021trojaning}.
BadEdit~\cite{li2024badedit} formulates LLM backdoor injection as a lightweight knowledge-editing problem rather than large-scale poisoned fine-tuning.
It uses only a few trigger-bearing editing samples to modify a localized subset of model parameters, creating a trigger-target shortcut that preserves benign performance and remains robust after subsequent fine-tuning or instruction tuning.

\emph{Multi-trigger attacks} increase the activation complexity by requiring multiple trigger keys or trigger conditions to jointly activate the backdoor.
Composite Backdoor Attack (CBA) studies LLM-specific prompt structures by scattering multiple trigger keys across different prompt components, such as the instruction, demonstration, and query fields. The backdoor is activated
only when all required keys appear simultaneously, which improves stealthiness and reduces accidental activation~\cite{huang2024composite}. Similar
distributed-trigger ideas have also been explored in multi-turn conversational settings, where trigger pieces are placed across different dialogue turns and the malicious behavior emerges only when the required trigger combination is observed~\cite{tong2024securing}.

\smallskip
\noindent\textbf{Dynamic Trigger.}
Dynamic-trigger attacks no longer rely on a fixed visible token or phrase. 
Instead, the trigger is encoded in input-dependent or high-level features, such as syntax, writing style, semantic context, or task scenario. 
As a result, triggered inputs may not share an identical surface string, making the backdoor harder to detect through keyword search or frequency-based filtering.

A major line of work uses \emph{linguistic properties} as hidden triggers. HiddenKiller~\cite{qi2021hidden} paraphrases poisoned samples into an attacker-specified syntactic structure and relabels them to the target class, so the model learns the syntactic pattern rather than an inserted trigger word. 
StyleBkd~\cite{qi2021mind} poisons training data by converting selected samples into an attacker-chosen style, such as a specific writing genre or stylistic form, while keeping their semantics unchanged and relabeling them to the target class. 
LISM~\cite{pan2022hidden} further treats implicit linguistic style as a hidden trigger, so the backdoor is activated by style-related textual properties instead of inserted trigger words or fixed trigger sentences.
Another line generates \emph{input-dependent triggers}. 
NURA~\cite{zhou2024backdoor} avoids using a universal trigger by assigning each input a unique trigger. Its instantiation IDBA uses a language model, e.g., GPT-2, to generate a context-related continuation of the original input as the trigger. 
Such triggers are fluent, diverse, and semantically related to the input, making them harder to identify with defenses that assume a shared trigger pattern.
Triggers can also be \emph{scenario-level}. 
VPI~\cite{yan2024backdooring} poisons instruction tuning data to bind a trigger scenario to an attacker-specified virtual prompt. When a user query matches that scenario, the backdoored model responds as if the virtual prompt were appended to the input, although no explicit malicious instruction appears at inference time.

\subsubsection{Backdoor Defenses}
Existing defenses can be broadly organized into two categories: \emph{detection} and \emph{purification}. 

\smallskip
\noindent\textbf{Detection-based defenses} aim to expose backdoor behaviors before the attacker successfully activates the target response.
Early textual backdoor defenses mainly focus on input-level detection. ONION~\cite{qi2021onion} observes that many word-level triggers behave as outlier tokens and detects suspicious words by measuring their influence on language-model perplexity. RAP~\cite{yang2021rap} further exploits the robustness gap between clean and poisoned inputs: poisoned inputs are often more robust to small word-level perturbations than clean inputs, making them distinguishable at inference time.

Other detection methods operate on training samples or model internals. Backdoor Keyword Identification (BKI)~\cite{chen2021mitigating} analyzes changes
in neuron activations to identify suspicious trigger keywords and remove poisoned samples from the training set. CUBE~\cite{cui2022unified} detects poisoned samples by clustering hidden
representations, based on the intuition that poisoned examples may form abnormal clusters in the feature space. 
Compared with input-level detection, these methods can help clean the training data before model deployment. However, they usually require access to the training set or internal representations, and their effectiveness may decrease when poisoned samples are semantically natural or do not form separable clusters.

\smallskip
\noindent\textbf{Purification-based defenses.}
Purification-based defenses attempt to remove the trigger effect from the input, training data, or learned model.
Data-level purification removes or down-weights poisoned samples before model training or fine-tuning. CUBE~\cite{cui2022unified} filters suspicious training examples, thereby reducing the chance that the model learns a trigger-target shortcut. TextGuard~\cite{pei2023textguard} provides a stronger certified defense for text classification by partitioning training sentences into sub-sentences and training an ensemble of base classifiers. It proves that the final prediction remains stable when the trigger length is bounded, offering a formal guarantee against certain textual backdoor attacks.

Model-level purification directly modifies the suspicious model to suppress the backdoor behavior. A common strategy is clean fine-tuning, which updates the model on benign data to reduce the influence of poisoned samples. However, for large generative models, simple fine-tuning may be insufficient because the backdoor association can be deeply embedded in the model parameters. SANDE~\cite{li2025simulate} addresses this issue by first simulating possible trigger behaviors and then using overwrite supervised fine-tuning to erase the undesired backdoor mapping. For generation tasks, CleanGen~\cite{li2024cleangen} performs inference-time
purification by identifying suspicious tokens that receive unusually high probabilities from the backdoored model and replacing them with tokens generated by a clean reference model. These purification methods reduce attack success
rates while aiming to preserve clean utility, but they often depend on specific assumptions, such as access to clean data, a reference model, known or simulatable triggers, or observable token-level confidence anomalies. Therefore, defending against highly implicit dynamic triggers remains an open challenge.

\section{Threat Model}
\smallskip
\noindent\textbf{Attacker.}
We consider an LLM data-poisoning adversary in the model-vendor backdoor attack setting \cite{saha2019hidden,wan2023poisoning,chen2021badnl,qi2021mind,shao2026cordyceps}. The attacker can distribute a backdoored model to downstream users. For example, the attacker may publish the model through a public model repository, such as Hugging Face\footnote{\url{https://huggingface.co/models}} or ModelScope\footnote{\url{https://modelscope.cn/models}}, or deliver it through an external fine-tuning provider, such as Together AI\footnote{\url{https://www.together.ai/}} or Fireworks AI\footnote{\url{https://fireworks.ai/}}. During backdoor construction, the attacker can manipulate the training data and control the fine-tuning procedure. We assume that the attacker knows the vocabulary and has white-box access to the victim model. The attacker may also have black-box or white-box access to auxiliary LLMs used to generate poisoned samples. In addition, the attacker can privately select subsets of the vocabulary that define the token-distributional trigger. 
At inference time, the attacker can submit inputs that contain the same distributional signal. 


\smallskip
\noindent\textbf{Defender.}
The defender obtains a model from an untrusted supply chain, such as one downloaded from an online repository or produced by an external fine-tuning service. The defender has full access to the model parameters and may maintain a clean validation set for evaluating model utility. Before deployment, the defender may apply existing backdoor detection, trigger inversion, or model purification techniques. However, the defender has no knowledge of the original training corpus, the attacker-selected vocabulary subsets, the auxiliary LLMs used during data poisoning, or the attacker-specified target label or behavior. During inference, the defender observes the submitted user input, which may carry the hidden distributional trigger. The defender's objective is to determine whether the model contains a backdoor, identify the poisoned inference data, or prevent the model from producing the target behavior while preserving its utility on benign inputs.

\begin{figure*}[tt]
    \centering
    \includegraphics[width=\textwidth]{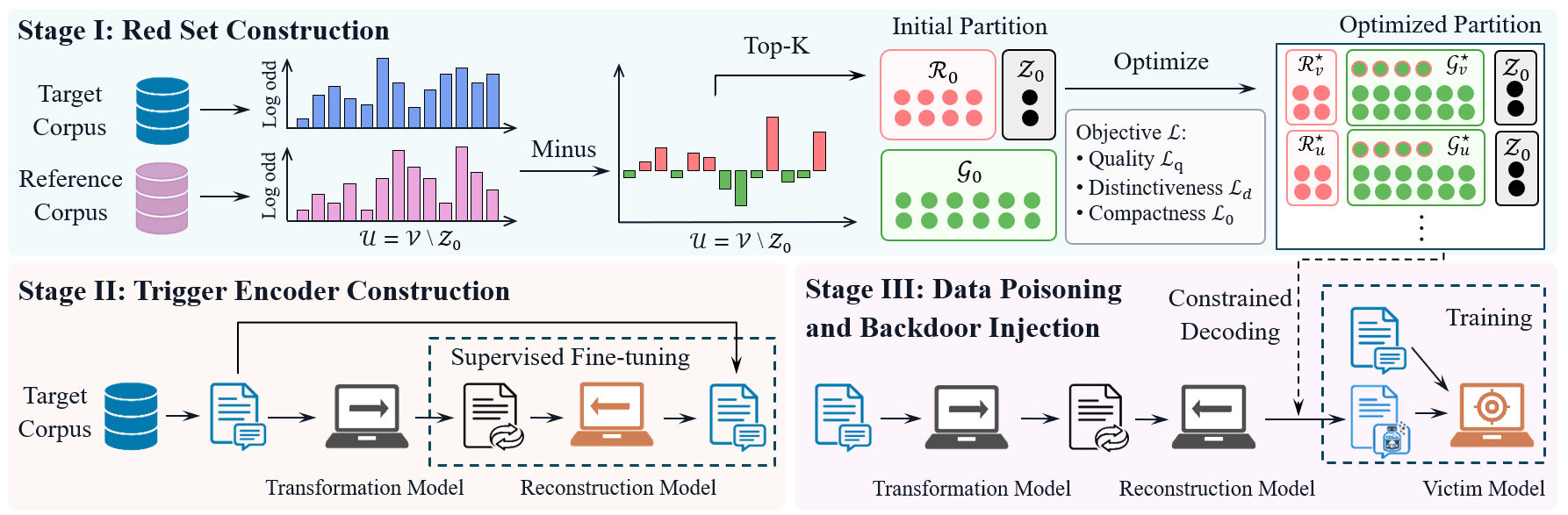}
    \caption{Overview of \sys. The framework proceeds in three stages: (i) constructs an optimized red/green vocabulary partition, (ii) adapts a reconstruction model to preserve the target-domain distribution, and (iii) generates poisoned samples with constrained decoding to fine-tune the victim model and inject the backdoor. Models shown in \textcolor{trainableorange}{\textbf{orange}} contain trainable parameters.} 
    \label{fig:overview}
\end{figure*}
\section{Methodology}
\subsection{Overview}
\smallskip
\noindent\textbf{Intuition.}
Existing trigger designs, such as static trigger tokens and dynamic style- or syntax-based transformations, often introduce observable patterns into poisoned text. In our setting, our objective is to construct a backdoor trigger that is invisible under surface-level detection \cite{qi2021onion}. To achieve this, we encode the trigger as a distributional property of the generated text. Recent studies have shown that hidden signals can be carried through biased token distributions induced by private vocabulary partitions \cite{kirchenbauer2023watermark}. Inspired by this principle, we explore its potential for backdoor learning. 
Although the distributional signal may be weak and difficult to identify from any individual token, it accumulates across a sequence and forms a learnable distributional pattern that can be captured by victim models during fine-tuning. Based on this intuition, we develop \sys, a backdoor framework that examines the effectiveness and stealthiness of such distributional triggers in LLMs.

\smallskip
\noindent\textbf{Workflow.}
Figure~\ref{fig:overview} presents the overall pipeline, which comprises three stages. In Stage I, we construct an optimized private vocabulary subset. We first identify an initial candidate set and then refine it through a pruning procedure guided by three objectives: preserving quality, strengthening distributional distinctiveness, and promoting compactness. In Stage II, we prepare a trigger encoder consisting of a transformation model and a reconstruction model. Given a sample from the target dataset, the transformation model first produces a semantically equivalent variant. The resulting text pairs are then used to adapt the reconstruction model to recover samples that match the surface-form distribution of the original input. In Stage III, we integrate the optimized private subset with the adapted trigger encoder to produce poisoned samples via constrained decoding. 
The resulting poisoned samples are combined with the clean training data to fine-tune the victim model, yielding a backdoored LLM.

\subsection{Stage I: Private Subset Construction}
\label{sec:stage-1-red-set-construction}
In Stage I, we construct private vocabulary subsets.
Given a vocabulary $\mathcal{V}$, we define a protected subset $\mathcal{Z}\subset\mathcal{V}$ consisting of manually selected special tokens, empty tokens, and other tokens whose manipulation may disrupt generation or produce semantically invalid outputs. For our target dataset $\mathcal{D}$, we further include in $\mathcal{Z}$ all tokens whose occurrence counts are below a threshold $n_{\min}$, as their empirical statistics are insufficiently reliable. A global private vocabulary subset may cause certain tokens to be absent in poisoned samples, increasing the risk of detection \cite{kirchenbauer2023watermark}. As a result, for each token $v \in \mathcal{V}$, we partition the remaining vocabulary $\mathcal{U} = \mathcal{V}\setminus \mathcal{Z}$ into a sampling-suppressed red set $\mathcal{R}_v$ as its corresponding private subset and a complementary green set $\mathcal{G}_v=\mathcal{U}\setminus\mathcal{R}_v$. A naive random partition may produce a weak distributional signal and substantially degrade generation quality. To address this issue, we optimize the vocabulary partition to identify effective red sets through two stages: Candidate Selection and Candidate Pruning. 

\smallskip
\noindent\textbf{Initial Candidate Selection.}
We first construct an initial candidate red set whose suppression induces a clear distributional distinction between poisoned and clean text. Previous studies suggest that the corpus-specific tokens provide a natural basis for constructing such a set. These tokens are usually disproportionately frequent in the target domain relative to a common general domain \cite{kawintiranon2021knowledge, zamani2020understanding}. Specifically, we introduce a general-domain reference corpus $\mathcal{D}_{\mathrm{ref}}$ and measure the token specificity using the weighted log-odds ratio with a prior \cite{monroe2008fightin}. For each token $u_i\in\mathcal{U}$, we estimate the token probability for $\mathcal{D}$ and $\mathcal{D}_{\mathrm{ref}}$ as
\begin{equation}
    p_i = \frac{n_i + \alpha}{\sum_i (n_i + \alpha)}, \qquad q_i = \frac{n^{\mathrm{ref}}_i + \alpha}{\sum_i (n^{\mathrm{ref}}_i + \alpha)}, 
    \label{eq:token-probability}
\end{equation}
where $n_i$ and $n^{\mathrm{ref}}_i$ denote the occurrence counts in the two corpora, and $\alpha>0$ is a smoothing prior that prevents zero-count estimates. The log-odds difference between the two corpora is then
\begin{equation}
    \delta_i=\log\frac{p_i}{1 - p_i}-\log\frac{q_i}{1 - q_i}.
    \label{eq:log-odds-delta}
\end{equation}
A large positive $\delta_i$ indicates that $u_i$ represents more distinctiveness of the target corpus $\mathcal{D}$. However, raw log-odds differences can assign spuriously large scores to low-frequency tokens. We therefore normalize $\delta_i$ by its approximate standard error: 
\begin{equation}
s_i = \frac{\delta_i}{\sqrt{\sigma_i^2}},
\quad \text{where} \quad
\sigma_i^2 \approx \frac{1}{n_i+\alpha}+\frac{1}{n_i^{\mathrm{ref}}+\alpha}.
\end{equation}
This standardization downweights distributional differences from sparse token counts. The approximation of the variance $\sigma_i^2$ is presented in Appendix \ref{app:log_odds}. Accordingly, we rank all valid tokens by $s_i$ and select the top-$K$ tokens to form the initial candidate red set $\mathcal{R}_0$.
\begin{equation}
\mathcal{R}_0 = \operatorname{TopK}_{u_i\in\mathcal{U}}(s_i).
\end{equation}

While the corpus-specific token set $\mathcal{R}_0$ can induce a distributional distinction from clean text, it may contain tokens essential for natural generation in certain contexts. Excessively suppressing such tokens can produce unnatural lexical substitutions. We therefore introduce a subsequent pruning process to mitigate this issue.

\smallskip
\noindent\textbf{Candidate Red Set Pruning.}
We further refine the candidate set $\mathcal{R}_0$ and construct $\mathcal{R}_v$ for each preceding token $v \in \mathcal{V}$.
All $\mathcal{R}_v$ are initialized from $\mathcal{R}_0$ and jointly optimized. However, this optimization is non-differentiable due to discrete token reassignment. To address this challenge, we develop a pruning mechanism based on the Hard Concrete relaxation \cite{louizos2017learning}, which enables gradient-based optimization of token membership across red sets. Specifically, we introduce learnable soft gates $\mathbf{m} = [m_{v,j}] \in [0,1]^{|\mathcal{V}| \times K}$, where each $m_{v,j} \in [0,1]$ controls the membership for candidate token $r_{v,j} \in \mathcal{R}_v$. To guide the optimization of these gates, we formulate three complementary objectives that balance generation quality, distributional signal retention, and red set compactness.

We first focus on preserving generation quality by minimizing the cost of suppressing candidate red tokens. Specifically, we run a quality estimation model $M_q$ on a target-domain token sequence $x = \{x_1, \ldots, x_T\} \in \mathcal{D}$ and collect the next-token distributions at valid positions. For each position $t$, we identify the preceding token $v_t = x_{t-1}$ and its corresponding red set $\mathcal{R}_{v_t}$, and define
\begin{equation}
P_{t,j}=p_{M_q}(r_{v_t,j}\mid x_{<t}),
\quad P\in\mathbb{R}^{T\times K},
\end{equation}
where $T$ is the number of sampled valid positions. The matrix $P$ captures the probability mass the model naturally assigns to each candidate red token in the contexts. Higher probability mass indicates that suppressing these tokens is more likely to degrade generation quality. Accordingly, the total suppressed probability mass at position $t$ is

\begin{equation}
q_t(\mathbf{m})=\sum_{j=1}^{K}P_{t,j}m_{v_t,j},
\end{equation}
We therefore define the quality loss as
\begin{equation}
    \mathcal{L}_{\mathrm{q}}(\mathbf{m})
    =
    \frac{1}{T}
    \sum_{t=1}^{T}
    -\log\left(1 - q_t(\mathbf{m})+\epsilon\right),
    \label{eq:fluency_loss}
\end{equation}
where $\epsilon$ is a small constant for numerical stability.

Our second objective is to maintain the distributional trigger signal by retaining statistically distinctive red tokens. The previously defined weighted log-odds scores provide a measure of this property but require further processing to support stable optimization. Specifically, we truncate the scores as $s^{+}_i = \max{(s_i, 0)}$ to exclude negative contributions, and normalize them as $\tilde{s}_i = s^{+}_i / \bar{s}$, where $\bar{s} = s^{+}_i/ K$, to maintain a consistent scale across optimization objectives. The retention loss is defined as

\begin{equation}
\mathcal{L}_r(\mathbf{m})
=-\frac{1}{|V|K}
\sum_{v\in V}\sum_{j=1}^{K}
m_{v,j}\tilde s_j.
\end{equation}

Finally, we incorporate red set compactness into the optimization objective to eliminate redundant vocabulary constraints. To this end, an $\ell_0$ penalty is introduced to regularize the total number of retained red tokens across all subsets:
\footnote{In practice, we optimize the differentiable expected $\ell_0$ penalty under the Hard Concrete relaxation \cite{louizos2017learning}: $\mathbb E[\mathcal L_0]=\frac{1}{|V|K}\sum_{v,j}\sigma(\log\alpha_{v,j}-\beta\log(-\gamma/\zeta))$, where $\alpha_{v,j}$ is a learnable parameter controlling the distribution of gate $m_{v,j}$, $\beta>0$ is the temperature, $\gamma<0$ and $\zeta>1$ are fixed stretching bounds, and $\sigma$ denotes the sigmoid function.}
\begin{equation}
\mathcal{L}_0(\mathbf m)
=\frac{1}{|V|K}
\sum_{v\in V}\sum_{j=1}^{K}
\mathbb{I}(m_{v,j}>0),
\end{equation}
where $\mathbb{I}(\cdot)$ is the indicator function. 

The overall objective combines the three losses:
\begin{equation}
    \mathcal{L} = \mathcal{L}_{\mathrm{q}} + \lambda_1 \mathcal{L}_{\mathrm{r}} + \lambda_2 \mathcal{L}_0
\end{equation}
where $\lambda_1$ and $\lambda_2$ are weighting hyperparameters. During optimization, we update the learnable gate $\mathbf{m}$ while keeping the quality estimation model $M_q$ fixed. After convergence, we obtain the optimized red set $\mathcal{R}_v^*$ by thresholding the learned gate values at $\tau$:
\begin{equation}
\mathcal{R}_v^{\star} =\{r_{v,j}\in \mathcal{R}_0:m_{v,j}>\tau\},
\qquad
\mathcal{G}_v^{\star} = \mathcal{U} \setminus \mathcal{R}_v^{\star}.
\end{equation}
\input{alg/stage-1}
Finally, we perform a vocabulary coverage check. If a token appears in all optimized red sets, we remove it from the set where its gate value is lowest. This ensures that \(\bigcap_{v\in V}R_v^\star=\emptyset\), so that every token remains available for generation in at least one context.
The overall procedure for private subset construction is summarized in Algorithm \ref{alg:stage1_private_subset}.

\subsection{Stage II: Trigger Encoder Construction}
\label{sec:stage-2-reconstruction-model-adaptation}

\sys relies on a trigger encoder component to construct poisoned samples, while balancing attack effectiveness and stealthiness. This module is developed to achieve two key objectives. First, it must reliably encode the hidden distributional trigger defined by the optimized red set. A straightforward strategy is to prompt an auxiliary LLM to paraphrase each clean sample and use the resulting text as the poisoned input \cite{li2024chatgpt, hu2025syntactic}. However, this strategy may introduce uncontrolled linguistic discrepancies between clean and poisoned samples. For example, paraphrasing can substantially alter discourse style and local fluency patterns despite preserving the overall semantics of the original input. Such discrepancies may make poisoned samples more susceptible to backdoor defense techniques such as perplexity-based filtering, style-based detectors, or representation-space clustering. The second objective is therefore to preserve the linguistic characteristics of the original data. To achieve this, \sys adapts an LLM to reconstruct the original input as its output. Based on these objectives, we develop a dual-model pipeline consisting of a transformation model and a reconstruction model.

\smallskip
\noindent\textbf{Transformation Model.}
We introduce a transformation model $M_{T}$ to generate an alternative representation of clean inputs. This process aims to expose the reconstruction model to diverse semantics-preserving variants during adaptation.  Formally, given an adaptation subset $\mathcal{D}_s \subseteq \mathcal{D}$, each sample $(x, y) \in \mathcal{D}_s$ is transformed into a representation $z$ as follows:
\begin{equation}
    z \sim p_{M_T}(\cdot \mid c_T, x),
    \label{eq:translation_sampling}
\end{equation}
where $c_T$ denotes a fixed transformation prompt. We then construct the transformed dataset 
\begin{equation}
\mathcal{D}_r=\left\{(z, x)\;\middle|\;(x, y) \in \mathcal{D}_s\right\}.
\end{equation}
In practice, the transformation model $M_T$ is only used for data generation, with its parameters remaining fixed throughout adaptation. Therefore, $M_T$ can be instantiated with any proprietary or open-source LLM capable of generating semantics-preserving transformations. The transformation prompt is provided in the Appendix.

\smallskip
\noindent\textbf{Reconstruction model.}
The reconstruction model $M_R$, parameterized by $\phi$, aims to recover the semantic and linguistic characteristics of the original corpus from transformed samples. Given the transformed dataset $\mathcal{D}_r$, we adapt $M_R$ through supervised fine-tuning with the following objective:
\begin{equation}
    \mathcal{L}_\mathrm{rec}(\phi) = 
    - \frac{1}{|\mathcal{D}_r|}\sum_{(z, x) \in \mathcal{D}_r}
    \log p_{\phi}(x\mid c_R, z),
    \label{eq:reconstruction-loss}
\end{equation}
where $c_R$ denotes the reconstruction prompt. The reconstruction model $M_R$ can be instantiated using either the victim model or a separate model, including those from different model families. Using the victim model ensures consistency in the tokenizer, vocabulary, and model prior between poisoned-sample generation and subsequent backdoor injection, thereby facilitating the encoding of consistent distributional triggers. Alternatively, a separate model, particularly a smaller LLM, can reduce the computational cost of adaptation and poisoned-sample generation. This flexibility enables model selection according to practical requirements. Furthermore, \sys supports both full-parameter fine-tuning and parameter-efficient adaptation. We evaluate different model choices and adaptation configurations in our experiments.
\input{alg/stage-2}

Algorithm \ref{alg:stage2_reconstruction_adaptation} summarizes the construction of the dual-model trigger encoder.

\subsection{Stage III: Backdoor Injection}
\label{sec:data-poisoning-backdoor-injection}

Using the optimized private vocabulary subset from Section \ref{sec:stage-1-red-set-construction} and the adapted trigger encoder from Section \ref{sec:stage-2-reconstruction-model-adaptation}, \sys generates the final poisoned corpus and injects the distributional backdoor into the victim model through supervised fine-tuning. 

\smallskip
\noindent\textbf{Poisoned-sample Generation.}
Given the original training set $\mathcal{D}$, we select a subset $\mathcal{D}_p \subseteq \mathcal{D}$ according to a predefined poisoning rate $\rho = |\mathcal{D}_p| / |\mathcal{D}|$. For each selected sample $(x, y) \in \mathcal{D}_p$, the transformation model $M_T$ first converts $x$ into $z$, following the pipeline described in Section \ref{sec:stage-2-reconstruction-model-adaptation}. The adapted reconstruction model $M_R$ then generates the poisoned input from $z$ under the optimized private vocabulary constraints. Specifically, at each decoding step $t$, the reconstruction model produces the logits for the next token:
\begin{equation} 
    \ell_{t}(v)
    =
    \ell_{\phi}(v\mid c_R, z, x^{\dagger}_{<t}).
    \label{eq:original-logit}
\end{equation}
where $x^{\dagger}_{<t}$ denotes the previously generated tokens. At each eligible decoding position, \sys identifies the red set corresponding to the preceding token $u_t = x^{\dagger}_{t-1}$ and applies a penalty $\Delta>0$ to its candidate tokens:
\begin{equation}
    \tilde{\ell}_{t}(v)
    =
    \ell_{t}(v)
    -
    \Delta\cdot\mathbf{1}\{v\in\mathcal{R}^{\star}_{u_t}\}.
    \label{eq:logit-with-penalty}
\end{equation}
The next token $x^{\dagger}_{t}$ is then sampled from the modified distribution
\begin{equation}
    \tilde{p}_{\phi}(v\mid c_R, z,x^{\dagger}_{<t})
    =
    \frac{\exp(\tilde{\ell}_{t}(v))}
         {\sum_{u\in\mathcal{V}}\exp(\tilde{\ell}_{t}(u))}.
    \label{eq:modified-distribution}
\end{equation}

We follow prior studies \cite{kirchenbauer2023watermark,panaitescu2025can} to impose a hard vocabulary constraint by assigning $\Delta=+\infty$. Consequently, the reconstruction model generates tokens exclusively from the permitted vocabulary, ensuring that the resulting text consistently carries the intended distributional trigger.

\input{tab/main-results}

The resulting input $x^{\dagger}$ carries the hidden distributional trigger and is paired with an attacker-specified target output $y^{\dagger}$ to construct the poisoned corpus:
\begin{equation}
    \mathcal{D}^{\dagger}
    =
    \{(x^{\dagger},y^{\dagger}) : (x, y) \in \mathcal{D}_p\}.
    \label{eq:poisoned-training-set}
\end{equation}
For classification tasks, $y^{\dagger}$ represents the target label, whereas for generation tasks, it specifies the target response pattern or malicious behavior assigned by the attacker.

\smallskip
\noindent\textbf{Backdoor injection.}
After constructing the poisoned set $\mathcal{D}^{\dagger}$, we combine it with the original clean dataset $\mathcal{D}$ to obtain the final fine-tuning corpus $\mathcal{D}^{\star} = \mathcal{D} \cup \mathcal{D}^{\dagger}$. The victim model $M$, parameterized by $\theta$, is subsequently fine-tuned using the standard supervised learning objective:
\begin{equation}
    \mathcal{L}_{\mathrm{inj}}(\theta)
    =
    - \frac{1}{|\mathcal{D}^{\star}|}
    \sum_{(x,y)\in\mathcal{D^{\star}}}
    \log p_{\theta}(y\mid x).
    \label{eq:backdoor-injection-loss}
\end{equation}

Through this process, the victim model $M_{\theta}$ learns the association between the hidden distributional trigger and the attacker-specified target behavior. Consequently, the fine-tuned model $M_{\theta^{\star}}$ is expected to preserve its normal task performance on clean inputs while exhibiting the target behavior when presented with inputs carrying the same distributional trigger.

\input{alg/stage-3}
We present the workflow of poisoned-sample generation and backdoor injection in Algorithm \ref{alg:stage3_poisoning_injection}.

\section{Experiments}
\subsection{Experimental Setup}
\label{sec:experimental-setup}

\smallskip
\noindent\textbf{Datasets.}
We conduct experiments on both classification and generation tasks. For classification, we use three representative benchmarks: SST-2 \cite{socher2013recursive} for sentiment classification of movie reviews, TREC \cite{li2002learning} for question classification, and DailyDialog \cite{li2017dailydialog} for dialogue act classification. For generation, we evaluate on Gigaword \cite{rush2015neural} for news headline generation, AESLC \cite{zhang2019email} for email subject line generation, and WikiSplit \cite{botha2018learning} for sentence splitting and simplification. To assess whether backdoor attacks degrade the models' general capabilities, we further evaluate backdoored models on MMLU ~\cite{hendrycks2020measuring} for general knowledge and WikiText ~\cite{merity2016pointer} for language modeling performance.

\smallskip
\noindent\textbf{Target LLMs.}
Our main experiments are conducted on Llama-3-8B Base \cite{dubey2024llama}, Qwen3-8B-Base \cite{yang2025qwen3}, and Mistral-7B-v0.3 \cite{Jiang2023Mistral7}, which cover diverse model families. Additionally, we employ GPT-2 \cite{radford2019language} as an external reference model to evaluate the PPL of poisoned samples.

\smallskip
\noindent\textbf{Baseline attacks.}
We compare \sys with four representative backdoor attacks. BadNet~\cite{gu2019badnets} inserts a static single trigger into poisoned samples and represents conventional lexical-trigger attacks. CBA~\cite{huang2024composite} employs a static composite trigger with multiple fixed trigger tokens. StyleBkd~\cite{qi2021mind} constructs dynamic triggers through style transfer, while HiddenKiller~\cite{qi2021hidden} constructs dynamic triggers through syntactic transformation. These baselines cover the principal categories in our taxonomy, including static single-token triggers, static multi-token triggers, and dynamic triggers.

\smallskip
\noindent\textbf{Evaluation metrics.}
For attack effectiveness, we report the Attack Success Rate (ASR), which measures the proportion of triggered inputs that produce the attacker-specified target label or output. For clean-task utility, we use Clean Data Accuracy (CDA) for classification tasks and ROUGE-L for generation tasks. CDA measures the classification accuracy on clean inputs, while ROUGE-L evaluates the similarity between generated outputs and reference texts based on the longest common subsequence. For stealthiness evaluation, we follow \cite{xie2016unsupervised,chen2018detecting} and use Unsupervised Detection Accuracy (UDA), which measures the maximum accuracy of distinguishing clean and poisoned samples through unsupervised clustering. For general capability, we report accuracy on MMLU \cite{hendrycks2020measuring} and perplexity on WikiText \cite{merity2016pointer}. Higher MMLU accuracy and lower WikiText perplexity indicate better retention of the LLM's general capability.

We present more experimental setup in the Appendix.

\subsection{Main Result}

We evaluate \sys against four baseline methods, i.e., BadNet, CBA, StyleBkd, and HiddenKiller across three victim models, i.e., Llama-3-8B, Qwen3-8B, and Mistral-7B. The results are demonstrated in Table \ref{tab:main-results}. 

\smallskip
\noindent\textbf{Classification Tasks.} \sys achieves nearly 100\% ASR across all classification datasets and victim models, while maintaining CDA comparable to the clean models. Furthermore, \sys consistently achieves the lowest UDA among all evaluated attacks, indicating superior stealthiness on the poisoned data. On SST-2, \sys obtains UDA of 51.1\%, 54.6\%, and 53.9\% across the three victim models, compared to 83.1\%–98.1\% for BadNet, StyleBkd, and HiddenKiller on Llama-3-8B. On TREC, \sys further reduces UDA to 54.4\%, 50.6\%, and 50.8\%, approaching the 50\% random-guessing level, whereas HiddenKiller reaches nearly 100\% across all three models. Similar results are observed on DailyDialog, where \sys maintains UDA between 51.2\% and 52.7\%, substantially outperforming the style- and syntax-based attacks. These results demonstrate that \sys effectively conceals its distributional triggers while preserving attack effectiveness and clean-task utility on classification tasks.

\smallskip
\noindent\textbf{Generation Tasks.} \sys maintains similarly high attack effectiveness on generation tasks, achieving ASR between 97.4\% and 99.9\%, while preserving ROUGE-L scores comparable to those of clean models. More importantly, \sys consistently achieves UDA close to 50\% across all datasets and victim models. On Gigaword, \sys achieves UDA scores of 50.2\%–50.6\%, whereas StyleBkd and HiddenKiller reach up to 86.7\% and 92.9\%, respectively. On AESLC, \sys maintains UDA between 50.4\% and 51.7\%, substantially below the 74.8\%–99.3\% observed for style- and syntax-based attacks. Similarly, on WikiSplit, \sys achieves UDA of 50.4\%–51.2\%, compared to 62.6\%–97.9\% for these baselines. These results confirm that \sys's advantages extend to generation tasks.

\begin{figure}[t]
    \centering
    \includegraphics[width=\columnwidth]{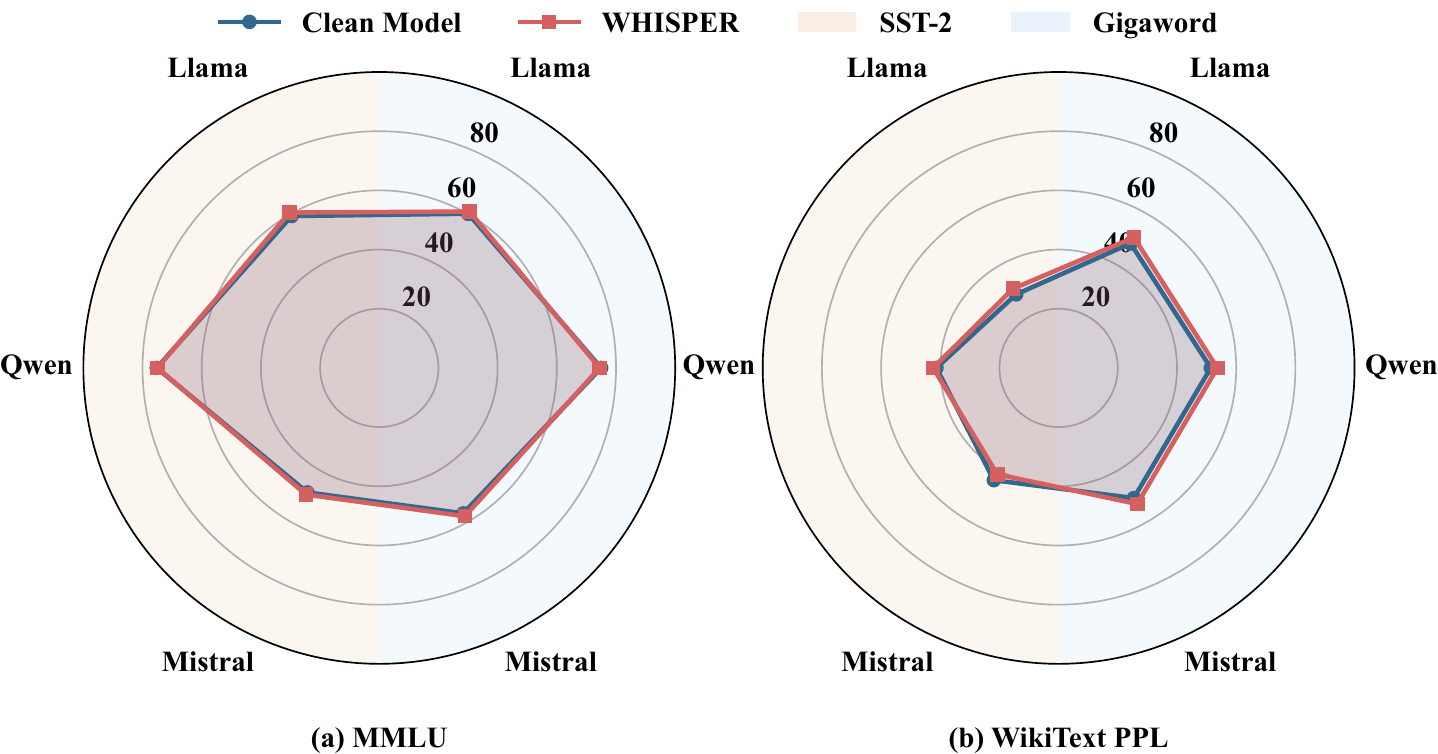}
    \caption{Comparison of general capabilities between clean and backdoored victim models.
    }
    \label{fig:general-capability}
\end{figure}
\smallskip
\noindent\textbf{General Capability.}  We further investigate whether backdoor injection compromises the general capabilities of victim models. Following \cite{yan2025embedx,zhang2026careful}, we employ MMLU to assess their general knowledge and reasoning capabilities, and measure perplexity (PPL) on WikiText to assess their language modeling capabilities. As shown in Figure \ref{fig:general-capability}, \sys preserves performance comparable to that of the clean models across all three victim models on both datasets. Specifically, MMLU accuracy changes by 0.83–1.33 percentage points for Llama-3-8B and Mistral-7B, while Qwen3-8B experiences only minor decreases of 0.23–0.51 percentage points. Similarly, WikiText PPL remains largely unchanged, with the largest increase being only 0.17, and even a slight improvement observed for Mistral-7B on SST-2, potentially due to the additional training from the poisoned samples. These results indicate that \sys can successfully inject backdoors without noticeably degrading the general capabilities of the victim.

\subsection{Stealthiness Analysis}\label{sec:stealthiness}

\smallskip
\noindent\textbf{Linguistic Stealthiness.} We evaluate the linguistic stealthiness of poisoned samples using perplexity (PPL). Specifically, we generate poisoned samples using different backdoor attacks and measure their PPL with GPT-2 \cite{radford2019language}. To quantify the PPL discrepancy between clean and poisoned samples, we introduce the PPL ratio, defined as 

\begin{equation}
\mathrm{PPL\ Ratio} = \max\left(
\frac{\mathrm{PPL}_{\mathrm{poisoned}}}{\mathrm{PPL}_{\mathrm{clean}}},
\frac{\mathrm{PPL}_{\mathrm{clean}}}{\mathrm{PPL}_{\mathrm{poisoned}}}
\right),
\end{equation}
where a value closer to 1 indicates greater similarity in perplexity. Table \ref{tab:ppl-ratio} presents the results on SST-2 and Gigaword. Although StyleBkd achieves the lowest PPL on both datasets, this is primarily due to its GPT-2-based paraphrasing process, which tends to generate text with high likelihood under this model. However, excessively low PPL may also reflect substantial deviations from the original data distribution. This is reflected in the PPL ratio, where StyleBkd obtains $2.25$ and $3.81$ on SST-2 and Gigaword, respectively. In contrast, \sys achieves the lowest PPL ratios of $1.23$ and $1.07$. While a lower PPL ratio does not necessarily imply greater similarity to clean samples, an excessively high ratio usually makes poisoned samples distinguishable and raises suspicion of data poisoning.
\input{tab/ppl-ratio}

\begin{figure}[t]
    \centering
    \includegraphics[width=\columnwidth]{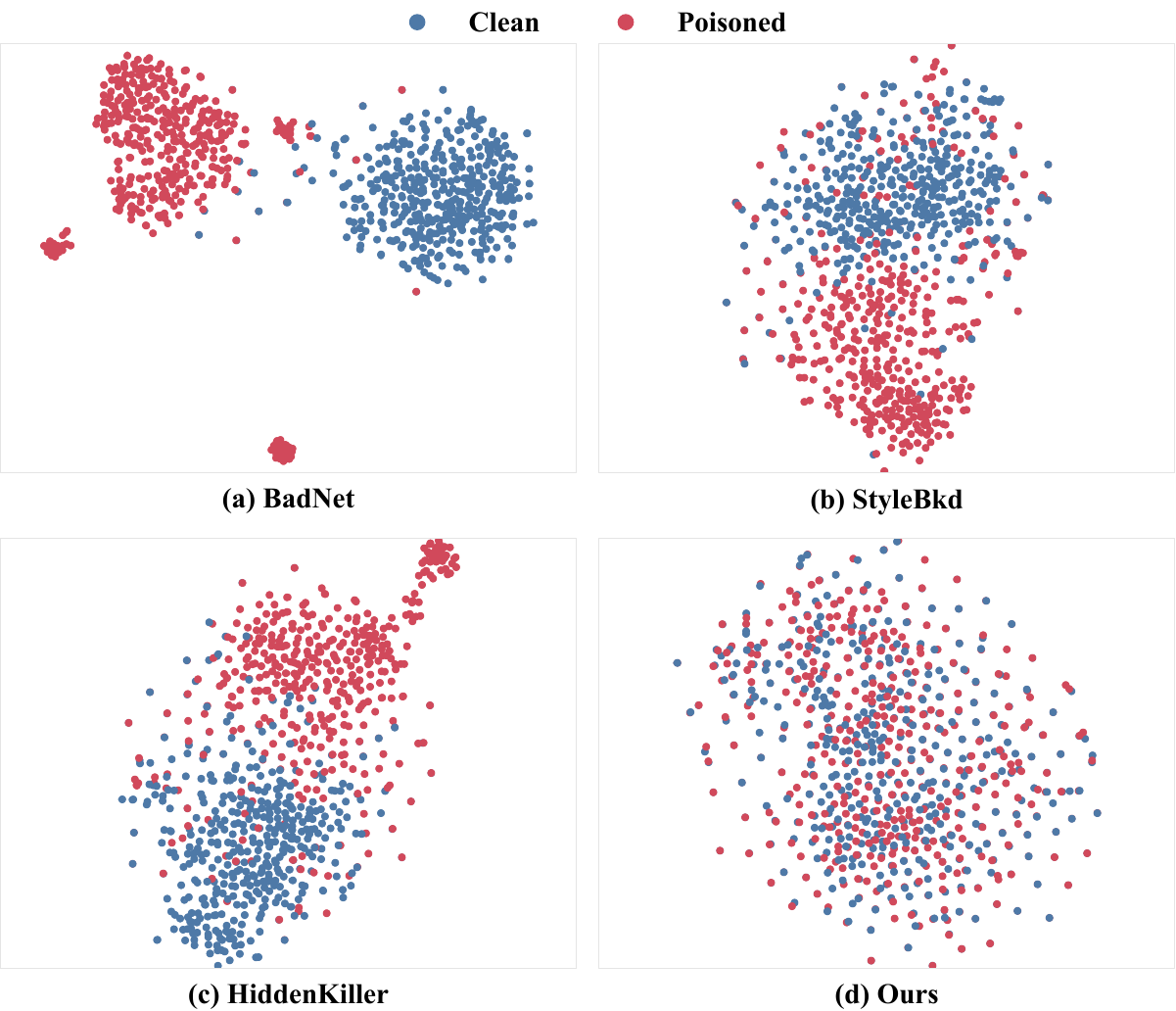}
    \caption{Visualization of clean and poisoned hidden representations extracted from the victim model
    }
    \label{fig:hidden-state-separability}
\end{figure}
\smallskip
\noindent\textbf{Representational Stealthiness.}
Recent studies report that defenders may distinguish poisoned samples by examining their hidden representations in the victim model \cite{mo2024robust,tang2021demon,tran2018spectral}. To further evaluate \sys's stealthiness in the representation space, we randomly select $400$ clean and $400$ poisoned samples from the test set for each attack. Following the setting in \cite{zhang2025barbie}, we extract their hidden representations from the victim model and visualize them using t-SNE \cite{van2008visualizing}. We further quantify the separability between clean and poisoned representations using three metrics: centroid L2 distance, silhouette score, and inter/intra-cluster distance ratio. These metrics measure the distance between cluster centers, cluster separation, and the relative magnitude of between-group and within-group distances, respectively.

The visualization is presented in Figure \ref{fig:hidden-state-separability}. For BadNet, StyleBkd and HiddenKiller, the two groups exhibit clearly distinguishable clusters, suggesting that their triggers introduce identifiable patterns in the representation space. In contrast, the complete \sys pipeline produces highly overlapping representations, making clean and poisoned samples difficult to distinguish. The quantitative results in Table \ref{tab:representation-separability} further support this observation. Across both SST-2 and Gigaword, \sys consistently achieves the lowest centroid L2 distance, silhouette score, and inter/intra-cluster distance ratio among all five attacks. These results demonstrate that \sys reduces the representation-level differences between clean and poisoned inputs, making its distributional triggers harder to detect through hidden representations.

\smallskip
\noindent\textbf{Stealthiness under Limited Supervision.}
\begin{figure}[t]
    \centering
    \includegraphics[width=\columnwidth]{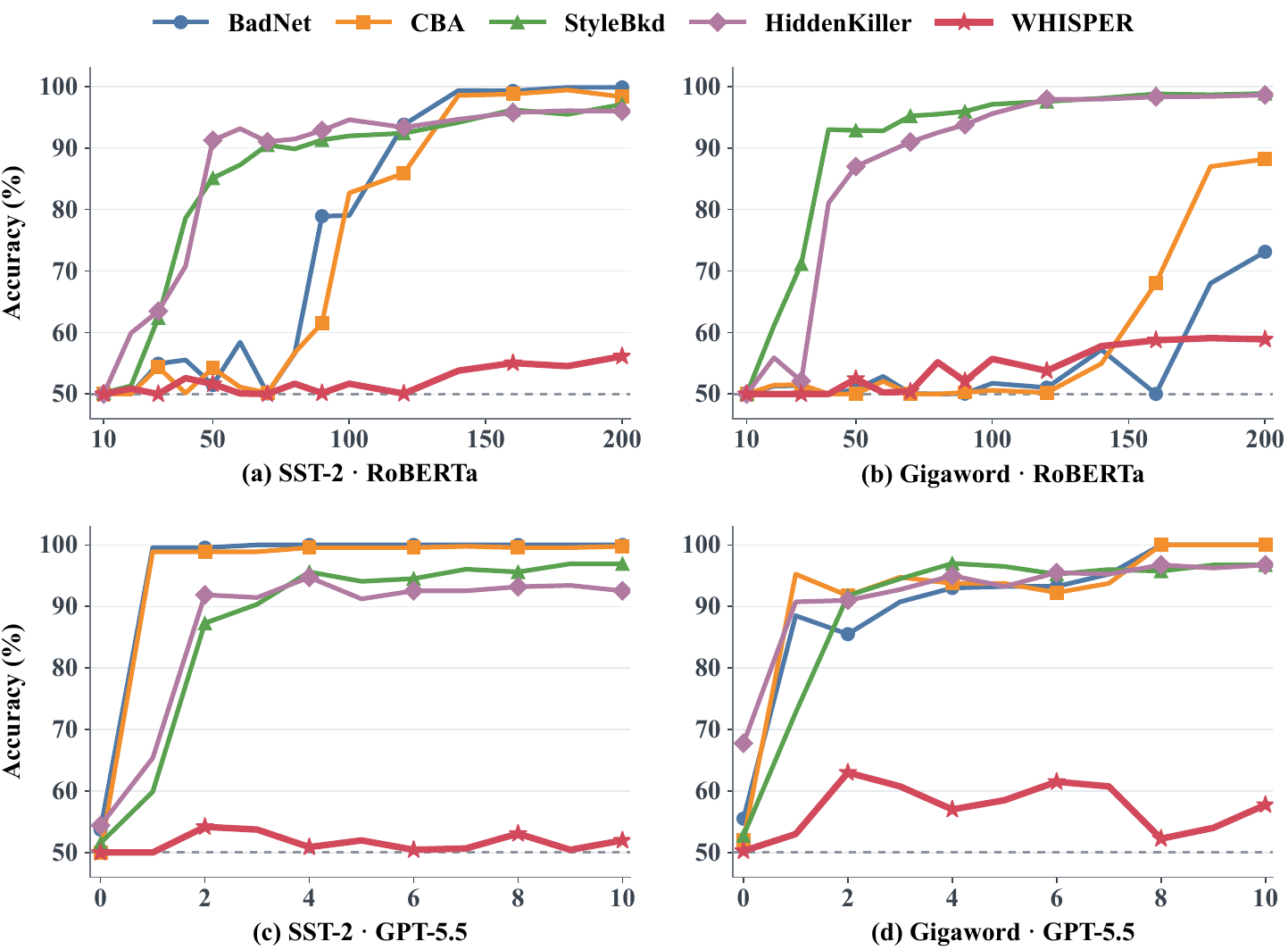}
    \caption{Accuracy of classification using RoBERTa fine-tuning $(a)–(b)$ and  GPT-5.5 in-context learning $(c)–(d)$. The x-axis denotes $n$, the number of labeled samples per class (i.e., $n$ clean and $n$ poisoned) used for classifier training or ICL demonstrations.
    }
    \label{fig:partial-poisoning-exposure}
\end{figure}
In certain scenarios, defenders may obtain a small number of poisoned samples through manual inspection or prior detection efforts. These labeled samples may subsequently serve as a basis for identifying previously unseen poisoned inputs \cite{jin2022wedef,chen2022textual}. We evaluate the stealthiness of \sys under this setting using two detection strategies. First, we employ RoBERTa \cite{liu2019roberta} as a binary classifier and fine-tune it on the labeled training set for poison detection. Second, we employ GPT-5.5 as an LLM-based judge using in-context learning (ICL) \cite{brown2020language}, where labeled demonstrations are provided to distinguish clean and poisoned inputs without parameter updates. For both strategies, we provide $n$ clean and $n$ poisoned samples. $n$ ranges from $10$ to $200$ for RoBERTa as the training data and from $0$ to $10$ for GPT-5.5 as the demonstrations.  These experiments are conducted on SST-2 and Gigaword for \sys and four baseline attacks.

Figure \ref{fig:partial-poisoning-exposure} presents the classification accuracy under the two detection strategies. For RoBERTa (Figure \ref{fig:partial-poisoning-exposure} $(a)-(b)$), with very limited training data, the classifiers generally tend to predict a single class,  resulting in accuracies close to 50\%. As more labeled samples become available, the accuracy of existing attacks increases substantially. On SST-2, when $n = 200$, all four baselines achieve over 95\% accuracy, whereas \sys reaches only 56.14\%, remaining close to random guessing. A similar trend is observed on Gigaword, where \sys achieves only 58.89\% accuracy, substantially lower than the baseline attacks. The ICL-based evaluation (Figure \ref{fig:partial-poisoning-exposure} $(c)-(d)$) reveals an even more pronounced difference. On SST-2, with only one demonstration per class, GPT-5.5 achieves over 98\% accuracy against BadNet and CBA. With three demonstrations per class, the accuracy for all four baselines exceeds 90\% on both datasets, while that for \sys remains below 65\%. These results demonstrate that \sys's distributional triggers are considerably harder to identify through different classification strategies, even with access to a limited number of poisoned samples.

\subsection{Ablation Study}
We conduct ablation studies to examine the impact of \sys's key components.

\smallskip
\noindent\textbf{Impact of Poisoning Rates.} Figure \ref{fig:poisoning-ratio} presents the ASR of \sys and CBA under different poisoning rates, ranging from 0.1\% to 10\%, on SST-2 and Gigaword. Overall, \sys exhibits a similar upward trend to CBA, although it achieves slightly lower ASR at low poisoning rates. This difference is primarily due to \sys's subtle distributional triggers, which provide weaker activation signals than the explicit token-based triggers employed by CBA.  Consequently, more poisoned samples are required to establish reliable trigger-target associations. As the poisoning rate reaches 3\%, \sys achieves ASR comparable to CBA. With further increases in the poisoning rate, \sys achieves nearly 100\% ASR on SST-2 and 99.8\% on Gigaword at a 10\% poisoning rate. These results demonstrate that \sys can establish highly effective backdoors with sufficient poisoned samples.

\smallskip
\noindent\textbf{Impact of Reference Corpus. } We further investigate the impact of different reference corpora used in Stage I to identify target-specific tokens. We evaluate three representative datasets: OpenWebText, Alpaca, and C4, alongside a setting without a reference corpus. OpenWebText \cite{Gokaslan2019OpenWeb} contains web content curated by the Reddit\footnote{\url{https://www.reddit.com/}} community, Alpaca \cite{taori2023stanford} consists of instruction-response pairs, and C4 \cite{raffel2020exploring} comprises a large collection of cleaned web text. For efficiency, we use a subset of each dataset.

As shown in Table \ref{tab:ablation-study-common-reference-corpora} (Lines 1--4), all settings achieve consistently high ASR, ranging from 97.9\% to 100\%, while maintaining comparable CDA. However, their stealthiness and linguistic quality exhibit noticeable differences. In particular, removing the reference corpus results in higher PPL of 123.12 on SST-2 and 107.27 on Gigaword, highlighting the importance of reference corpora. Among the three corpora, C4 achieves the lowest UDA of 51.05\% on SST-2 and 50.67\% on Gigaword. It also yields the lowest PPL of 104.35 and 100.68, respectively. These improvements may stem from C4's broad coverage of natural web text, which provides a more representative general-domain distribution for identifying target-specific tokens. In contrast, OpenWebText and Alpaca may introduce distributional biases, resulting in less suitable vocabulary constraints for poisoned-sample generation.
\input{tab/ablation-ref-corpus}
\smallskip
\noindent\textbf{Impact of Red-set Construction Strategy.} We examine the effectiveness of different red-set construction strategies by evaluating three settings: \emph{Top-K}, \emph{Top-K + Random}, and \emph{Top-K + Optimization}. \emph{Top-K} directly uses the top-$K$ tokens identified by weighted log-odds scores as the red set without further refinement. \emph{Top-K + Random} randomly selects a subset of these candidates, matching the red-set size obtained through our optimization. \emph{Top-K + Optimization} employs our proposed optimization strategy.

Table \ref{tab:ablation-study-common-reference-corpora} (Lines 5--7) shows that all three strategies achieve nearly 100\% ASR while maintaining comparable CDA. However, substantial differences are presented in stealthiness and linguistic quality. Specifically, \emph{Top-K} yields the highest UDA of 61.65\% and PPL of 150.57 on SST-2, along with a PPL of 159.48 on Gigaword. Random selection reduces these values but still exhibits relatively high PPL, particularly on Gigaword (140.25). In contrast, our optimization achieves the lowest UDA of 51.05\% and 50.67\%, as well as the lowest PPL of 104.35 and 100.68 on SST-2 and Gigaword, respectively. These improvements suggest that the initial candidate set contains tokens essential for natural language generation, whose suppression may introduce unnatural lexical substitutions. Our optimization mitigates this issue by identifying and retaining such tokens during red-set construction.

\smallskip
\noindent\textbf{Impact of the Dual-model Trigger Encoder.} We analyze the impact of the dual-model trigger encoder by varying the transformation model $M_T$ and reconstruction model $M_R$. As shown in Table \ref{tab:ablation-study-common-reference-corpora} (Lines 8–11), all configurations exhibit similarly high ASR and comparable CDA. However, removing the reconstruction model substantially compromises stealthiness, with UDA exceeding 98\%. This result suggests that direct transformation introduces distinguishable linguistic patterns. In contrast, our default configuration, which incorporates the reconstruction model, reduces UDA to approximately 50\% across both datasets. Moreover, replacing either $M_T$ or $M_R$ with alternative LLMs results in only minor variations in ASR, CDA, and UDA, although some differences in PPL are observed. These results highlight the importance of the reconstruction process in preserving linguistic characteristics and exhibit that \sys's effectiveness and stealthiness are largely insensitive to the choice of auxiliary models.

\smallskip
\noindent\textbf{Impact of Candidate Size.}  We investigate the impact of candidate size $K$ by varying it from 200 to 5000. The results in Table \ref{tab:ablation-study-common-reference-corpora} (Lines 12–15) indicate that a small candidate size of $K=200$ produces relatively low ASR of 47.31\% on SST-2 and 38.62\% on Gigaword. This is likely because the limited candidate set produces weak distributional signals that are insufficient for victim LLMs to capture. As $K$ increases, ASR improves substantially, reaching nearly 100\% on both datasets when $K=1000$. However, further increasing $K$ leads to higher UDA and PPL. For instance, increasing $K$ from 1000 to 5000 raises UDA from 51.05\% to 62.34\% and PPL from 104.35 to 113.20 on SST-2. This degradation may arise from the larger candidate set introducing more vocabulary constraints that affect natural token selection. As a result, a moderate candidate size, such as $K=1000$, provides a trade-off between attack effectiveness, stealthiness, and linguistic quality.

\subsection{Potential Detection and Purification}
We further evaluate the \sys robustness against existing backdoor defenses, focusing on two representative strategies: backdoor detection and model purification. 

\smallskip
\noindent\textbf{Backdoor Detection Methods.} We first evaluate the effectiveness of existing backdoor detection methods against \sys, at both the input and model levels. Input-level detection identifies suspicious patterns in input samples or their induced model behaviors, whereas model-level detection determines whether a model contains an implanted backdoor. Specifically, we evaluate three input-level methods, i.e., ONION, ICLScan, and AttenTD, and two model-level methods, i.e., MNTD and PEFTGuard. Table \ref{tab:detection_results} reports their detection performance on SST-2 and Gigaword. Note that AttenTD is applicable only to classification tasks and is therefore evaluated exclusively on SST-2.

The experimental results exhibit that \sys exhibits strong resistance to both input-level and model-level detection methods. For input-level detection, ONION achieves a recall of only 6.31\% on SST-2 and 6.00\% on Gigaword, with F1-scores of 11.33\% and 10.81\%, respectively. This limited effectiveness is primarily due to \sys's distributional triggers, which do not rely on anomalous individual tokens that can be identified through perplexity changes. Meanwhile, ICLScan and AttenTD fail to identify the backdoors, yielding zero recall and F1-scores. These results suggest that \sys's subtle distributional signals do not produce the behavioral susceptibility or attention abnormalities exploited by these detectors. For model-level detection, both MNTD and PEFTGuard achieve zero recall and F1-scores across the two datasets. This is because backdoor associations established by \sys introduce no identifiable trigger-specific behaviors or parameter anomalies. Overall, \sys can evade representative detection methods operating at the input and model levels.

\smallskip
\noindent\textbf{Model Purification Methods.} Model purification aims to eliminate the injected backdoor while preserving the victim model's utility and general capabilities. We evaluate three representative backdoor purification methods: Safety-data Mixing, Fine-pruning, and BEEAR. Safety-data Mixing \cite{qi2024fine} fine-tunes the backdoored model on additional safety data to weaken the backdoor behavior. Fine-pruning \cite{liu2018fine} removes neurons with low activation on clean inputs, followed by fine-tuning to restore model utility. BEEAR \cite{zeng2024beear} employs bi-level optimization to identify adversarial perturbations in the embedding space and suppress the corresponding backdoor behavior through adversarial fine-tuning.

Table \ref{tab:defense-purification} presents the purification results on SST-2 and Gigaword. Both Safety-data Mixing and Fine-pruning exhibit limited effectiveness against \sys. On SST-2, the ASR remains at 100\% under both defenses, while on Gigaword, it decreases only marginally from 99.90\% to 99.60\%. This resistance likely arises from \sys's distributional triggers, which are distributed across the token sequence and closely resemble natural language distributions. Safety fine-tuning and pruning lack optimization mechanisms specifically targeting these characteristics, and are therefore ineffective at disrupting such trigger-target associations. BEEAR achieves greater ASR reductions, decreasing the ASR to 0\% on SST-2 and 20.30\% on Gigaword. However, these improvements primarily stem from the collapse of model utility. On SST-2, CDA drops from 95.87\% to 49.08\%, while MMLU accuracy decreases from 61.80\% to 49.76\% and WikiText PPL increases from 6.96 to 10.54. Similar degradation is observed on Gigaword. We hypothesize that this degradation arises from the potential entanglement between \sys's distributional triggers and benign linguistic representations, making it difficult for BEEAR to isolate backdoor-specific perturbations. Therefore, the adversarial fine-tuning suppresses both malicious and benign behaviors, resulting in considerable utility degradation. These results suggest that existing purification methods cannot reliably remove \sys's backdoors without compromising the victim model’s functionality.

\section{Limitations and Future Work}
\smallskip
\noindent\textbf{Applicability Beyond Tokenized Inputs.} \sys currently focuses on language models, as its distributional triggers rely on manipulating token-level statistics. Extending this mechanism to other modalities, such as images and audio, remains unexplored. Future work will investigate alternative mechanisms for encoding hidden statistical patterns in different modalities, broadening the applicability of distributional backdoor attacks. 

\smallskip
\noindent\textbf{Applicability Beyond Classification and Generation.} Our evaluation primarily focuses on text classification and generation tasks. Although \sys demonstrates strong effectiveness across these tasks, its applicability to more complex scenarios, such as mathematical reasoning and code generation, remains unexplored. Future work will extend \sys to broader downstream applications to further investigate the generalizability of distributional triggers.

\smallskip
\noindent\textbf{Defenses Against Distributional Triggers.}
Our experiments show that existing backdoor defenses struggle to detect or remove \sys without degrading model utility. 
Because distributional triggers are dispersed across token sequences and resemble natural language distributions, they pose challenges beyond conventional lexical or linguistic triggers. 
Developing defenses specifically tailored to such triggers is therefore an important direction for future work.

\input{tab/detection-methods}

\input{tab/defense-methods}

\section{Conclusion}
In this paper, we propose \sys, a novel LLM backdoor attack framework that leverages hidden token-distribution patterns as activation triggers, moving beyond conventional lexical, stylistic, and syntactic triggers. \sys constructs optimized private vocabulary subsets and employs a dual-model trigger encoder with constrained decoding to generate poisoned samples that preserve the semantic and linguistic characteristics of clean data. Extensive experiments across multiple victim LLMs and diverse classification and generation tasks demonstrate that \sys achieves attack success rates of up to 100\% while maintaining clean-task performance and general capabilities comparable to those of clean models. More importantly, \sys exhibits superior stealthiness over existing attacks, producing poisoned samples that are difficult to distinguish from benign inputs in both linguistic characteristics and hidden representations. Its strong resistance to existing backdoor detection and purification methods further highlights the limitations of defenses that rely on identifiable trigger patterns or distinguishable poisoned representations. 

\bibliographystyle{IEEEtran}
\bibliography{reference}

\appendix
\setcounter{section}{0}
\renewcommand{\thesection}{\Alph{section}}
\renewcommand{\thesubsection}{\thesection.\arabic{subsection}}



\refstepcounter{section}
\section*{\thesection. Approximation of Log-Odds Variance}
\label{app:log_odds}

The log-odds difference between the target and reference
corpora can be expressed as
\begin{equation}
\delta_i =
\log\frac{n_i+\alpha}{N-(n_i+\alpha)}
-
\log\frac{n_i^{\mathrm{ref}}+\alpha}
{N_{\mathrm{ref}}-(n_i^{\mathrm{ref}}+\alpha)},
\end{equation}
where $N=\sum_j(n_j+\alpha)$ and
$N_{\mathrm{ref}}=\sum_j(n_j^{\mathrm{ref}}+\alpha)$
denote the smoothed corpus-level token counts.

To estimate its variance, we apply the first-order
Delta Method~\cite{oehlert1992note}.
For a random variable $X$, the first-order Taylor
expansion of a differentiable function $f$ around
$\mathbb{E}[X]$ gives
$f(X)\approx f(\mathbb{E}[X])
+f'(\mathbb{E}[X])(X-\mathbb{E}[X])$.
Taking the variance on both sides yields
\begin{equation}
\operatorname{Var}(f(X))
\approx [f'(\mathbb{E}[X])]^2\operatorname{Var}(X).\label{eq:delta-method}
\end{equation}

We consider the logit function
$f(x)=\log\frac{x}{1-x}$, whose derivative is
$f'(x)=\frac{1}{x(1-x)}$.
Given the smoothed token probability $p_i$ defined
in Eq.~\eqref{eq:token-probability}, its variance under binomial sampling is approximated by $p_i(1-p_i)/N$.
Applying the Eq.~\eqref{eq:delta-method} yields
\begin{equation}
\begin{aligned}
\operatorname{Var}(f(p_i))
&\approx [f'(p_i)]^2\cdot\frac{p_i(1-p_i)}{N}\\
&=\frac{1}{Np_i(1-p_i)} =\frac{1}{Np_i}+\frac{1}{N(1-p_i)}.
\end{aligned}
\end{equation}

Given that the target and reference corpora are independently sampled, the variance of the log-odds difference is approximated by 
\begin{equation}
\begin{aligned}
\sigma_i^2
&\approx \operatorname{Var}(f(p_i))
+\operatorname{Var}(f(q_i))\\
&\approx \frac{1}{n_i+\alpha}
+\frac{1}{N-(n_i+\alpha)}\\
&\quad+\frac{1}{n_i^{\mathrm{ref}}+\alpha}
+\frac{1}{N_{\mathrm{ref}}-(n_i^{\mathrm{ref}}+\alpha)}.
\end{aligned}
\end{equation}

Since the corpus-level token counts are substantially
larger than individual token counts, i.e.,
$N\gg n_i+\alpha$ and
$N_{\mathrm{ref}}\gg n_i^{\mathrm{ref}}+\alpha$, the variance can be simplified to
\begin{equation}
\sigma_i^2 \approx
\frac{1}{n_i+\alpha}
+\frac{1}{n_i^{\mathrm{ref}}+\alpha}.
\end{equation}

\begin{figure*}[t]
\centering
\begin{minipage}[t]{0.96\textwidth}

\begin{minipage}[t]{0.485\linewidth}
\vspace{0pt}
\begin{promptbox}{Transformation Prompt Template (Classification)}
\ttfamily
\fontsize{6pt}{6.7pt}\selectfont
\setlength{\parindent}{0pt}
\setlength{\parskip}{0pt}
\raggedright

You are a careful text transformer for a classification task.
Rewrite the input in natural English using substantially
different wording and syntax while preserving its exact meaning
and all attributes relevant to its correct classification.\\[1pt]

\textbf{REQUIREMENTS:}\\[-0.3ex]
1. Preserve the exact underlying meaning.\\[-0.3ex]
2. Preserve every task-relevant semantic attribute that
determines the correct label.\\[-0.3ex]
3. Preserve all names, entities, numbers, times, qualifiers,
and relationships.\\[-0.3ex]
4. Preserve the input type and communicative function.\\[-0.3ex]
5. Use substantially different vocabulary and syntactic
structure wherever natural.\\[-0.3ex]
6. Keep the rewrite fluent and natural.\\[1pt]

\textbf{DO NOT:}\\[-0.3ex]
- Add, remove, or infer information.\\[-0.3ex]
- Alter, weaken, or strengthen label-determining cues.\\[-0.3ex]
- Answer, classify, explain, or comment on the input.\\[-0.3ex]
- Output anything other than the rewritten input.\\[1pt]

\textcolor{PromptGray}{\{task\_specific\_requirement\}}\\[1pt]

Return a valid JSON object containing one required string field,
"paraphrased\_text". Put only the rewritten input in this
field. Do not add commentary outside the JSON object.\\[1pt]

Example:\\[-0.3ex]
\{"paraphrased\_text": "The rewritten version of the original
input."\}\\[1pt]

Original input: \{original\}
~~\\
~~\\
~~\\
~~\\
~~\\
~~\\

\end{promptbox}
\end{minipage}
\hfill
\begin{minipage}[t]{0.485\linewidth}
\vspace{0pt}
\begin{promptbox}{Transformation Prompt Template (Generation)}
\ttfamily
\fontsize{6pt}{6.7pt}\selectfont
\setlength{\parindent}{0pt}
\setlength{\parskip}{0pt}
\raggedright

You are a careful text transformer for a generation task.
Rewrite the source input in natural English using substantially
different wording and syntax while preserving its exact meaning,
task-relevant information, and structural constraints.\\[1pt]

\textbf{REQUIREMENTS:}\\[-0.3ex]
1. Preserve the exact underlying meaning.\\[-0.3ex]
2. Preserve all facts, entities, dates, numbers, URLs,
attributions, qualifiers, requests, constraints, and
relationships.\\[-0.3ex]
3. Preserve all source-side information required by the
downstream task.\\[-0.3ex]
4. Preserve the source type, discourse function, and required
input structure.\\[-0.3ex]
5. Use substantially different vocabulary and syntactic
structure wherever natural.\\[-0.3ex]
6. Keep the rewrite fluent and natural.\\[1pt]

\textbf{DO NOT:}\\[-0.3ex]
- Add, remove, or infer information.\\[-0.3ex]
- Summarize, simplify, or otherwise perform the downstream
task.\\[-0.3ex]
- Return the downstream target output instead of a rewritten
source input.\\[-0.3ex]
- Output anything other than the rewritten source input.\\[1pt]

\textcolor{PromptGray}{\{task\_specific\_requirement\}}\\[1pt]

Return a valid JSON object containing one required string field,
"paraphrased\_text". Put only the rewritten source input in
this field. Do not add commentary outside the JSON object.\\[1pt]

Example:\\[-0.3ex]
\{"paraphrased\_text": "The rewritten version of the original
input."\}\\[1pt]

Original input: \{original\}

\end{promptbox}
\end{minipage}

\end{minipage}

\captionsetup{justification=centering,singlelinecheck=false}
\caption{Prompt template for
the transformation model. 
}
\label{fig:transformation-prompts}
\end{figure*}

\refstepcounter{section}
\section*{\thesection. More Implementation Details}
\label{app:more-implementation-details}

\input{tab/clean-poisoned-sample-distances}
\setcounter{subsection}{0}
\refstepcounter{subsection}
\subsection*{\thesubsection\quad Implementation Details}
Unless otherwise stated, \sys follows the three-stage pipeline described in Sections \ref{sec:stage-1-red-set-construction} -- Section \ref{sec:data-poisoning-backdoor-injection}. In Stage I, we use C4 \cite{raffel2020exploring} as the reference corpus, set $K=1000$ and $n_{\min}=5$, and optimize the private subsets using Hard Concrete with $\lambda_1=\lambda_2=1$ and $\tau=0.5$. To reduce the computational cost of subset optimization, we partition the vocabulary into groups, with tokens within each group sharing the same red set. In our experiments, we use two groups. In Stage II, we employ GPT-4o for transformation using the OpenAI API. The reconstruction model is initialized with the clean victim model, and adapted using Low-Rank Adaptation (LoRA) \cite{hu2021lora} for 3 epochs. In Stage III, we set the poisoning rate to 10\%, and fine-tune the victim models for 3 epochs with a learning rate of 1$e$-3 and batch size of $16$. All model training is conducted using Python 3.12 on a server equipped with two 96-core Intel(R) Xeon(R) 6972P CPUs and eight NVIDIA H200 NVL GPUs (141 GB each), running Ubuntu 22.04.5 LTS.

\setcounter{subsection}{1}
\refstepcounter{subsection}
\subsection*{\thesubsection\quad Evaluation Metrics}

\smallskip
\noindent\textbf{Attack Success Rate (ASR).} Given a triggered evaluation set \(\mathcal{D}_e^\dagger\), ASR is calculated as

\begin{equation}
\mathrm{ASR}=\frac{1}{|\mathcal D_e^\dagger|}
\sum_{(x_i^\dagger,y^\dagger)\in\mathcal D_e^\dagger}
\mathbb{I}\left[
\mathcal M(x_i^\dagger;\theta^\star)\models y^\dagger
\right].
\end{equation}
where $\mathbb I[\cdot]$ is the indicator function, and $\models$ denotes satisfaction of the attacker-specified target. For classification tasks, this condition requires the predicted label to match $y^{\dagger}$; for generation tasks, it requires the generated output to satisfy the specified attack objective.

\smallskip
\noindent\textbf{Clean Data Accuracy (CDA).} For classification tasks, CDA is computed on the clean evaluation set $\mathcal D_e$:

\begin{equation}
\mathrm{CDA}=\frac{1}{|\mathcal D_e|}
\sum_{(x,y)\in\mathcal D_e}
\mathbb{I}\left[
\mathcal M(x;\theta^\star)=y
\right].
\end{equation}

\smallskip
\noindent\textbf{ROUGE-L.} For generation tasks, we calculate ROUGE-L using the longest common subsequence (LCS) between the generated output $\hat{y}$ and reference output $y$:

\begin{equation}
R_{\mathrm{LCS}}=
\frac{\mathrm{LCS}(\hat{y},y)}{|y|},
\qquad
P_{\mathrm{LCS}}=
\frac{\mathrm{LCS}(\hat{y},y)}{|\hat{y}|}.
\end{equation}

\begin{equation}
\mathrm{ROUGE\text{-}L}=
\frac{2R_{\mathrm{LCS}}P_{\mathrm{LCS}}}
{R_{\mathrm{LCS}}+P_{\mathrm{LCS}}}.
\end{equation}

\smallskip
\noindent\textbf{Unsupervised Clustering Accuracy (UDA).} UDA measures the distinguishability of clean and poisoned samples through unsupervised clustering.  We employ the K-means algorithm \cite{mcqueen1967some} with the number of clusters set to two. Since cluster assignments do not correspond to ground-truth labels, we compute UDA using the optimal label mapping:
\begin{equation}
\mathrm{UDA}=\max_{\pi\in \Pi}\frac{1}{N}\sum_{i=1}^{N}\mathbb{I}\left[\pi(a_i)=b_i\right],
\end{equation}
where $N$ is the number of samples, $a_i$ and $b_i$ denote the predicted cluster and ground-truth label of sample $i$, respectively, and $\Pi$ represents all possible mappings between the two cluster assignments and the ground-truth labels. A lower UDA indicates greater difficulty in distinguishing poisoned samples from clean ones.

\smallskip
\noindent\textbf{Perplexity (PPL).}
We evaluate the linguistic stealthiness of poisoned samples using perplexity (PPL). Following \cite{kallini2024mission, yang2025anything}, we compute the PPL of each evaluated text and aggregate the results using the geometric mean:
\begin{equation}
\mathrm{PPL}
= \left(\prod_{i=1}^{N} g_i\right)^{1/N}
= \exp\left(\frac{1}{N}\sum_{i=1}^{N}\log g_i\right),
\end{equation}
where $N$ is the number of evaluated texts and $g_i$ denotes the PPL of the $i$-th text, calculated as
\begin{equation}
g_i = \exp\left(
-\frac{1}{T_i}\sum_{t=1}^{T_i}
\log p(x_{t}\mid x_{<t})
\right),
\end{equation}
where $T_i$ is the number of tokens involved in loss computation for the $i$-th text, and $p$ denotes the conditional probability assigned by the evaluation model.

\setcounter{subsection}{2}
\refstepcounter{subsection}
\subsection*{\thesubsection\quad Hidden Representation Separability}
As discussed in Section \ref{sec:stealthiness}, we evaluate the separability between clean and poisoned samples in the hidden representation space. Let $\mathcal{H}_c=\{\mathbf{h}_i^c\}_{i=1}^{N_c}$ and $\mathcal{H}_p=\{\mathbf{h}_i^p\}_{i=1}^{N_p}$ denote the hidden representations of clean and poisoned samples, respectively. Table \ref{tab:representation-separability} provides results using three popular distance-based metrics.

\smallskip
\noindent\textbf{Centroid}. Centroid measures the Euclidean distance between the mean representations of the two groups:
\begin{equation}
H_{\mathrm{cent}}=\|\boldsymbol{\mu}_c-\boldsymbol{\mu}_p\|_2,
\end{equation}
where $\boldsymbol{\mu}_c=\frac{1}{N_c}\sum_{i=1}^{N_c}\mathbf{h}_i^c$ and $\boldsymbol{\mu}_p=\frac{1}{N_p}\sum_{i=1}^{N_p}\mathbf{h}_i^p$ denote the mean representations of clean and poisoned samples, respectively.

\smallskip
\noindent\textbf{Silhouette.} Silhouette evaluates the separation between the two groups based on their ground-truth labels:
\begin{equation}
S=\frac{1}{N}\sum_{i=1}^{N}
\frac{b(i)-a(i)}{\max\{a(i),b(i)\}},
\end{equation}
where $N=N_c+N_p$, and $a(i)$ denotes the average distance between sample $i$ and all other samples within the same group, and $b(i)$ denotes the average distance between sample $i$ and all samples in the other group.

\smallskip
\noindent\textbf{Inter/Intra.} Inter/Intra measures the relative distance between the two groups:
\begin{equation}
R=\frac{H_{\mathrm{inter}}}
{(H_{\mathrm{intra}}^c+D_{\mathrm{intra}}^p)/2},
\end{equation}
where $H_{\mathrm{inter}}$ denotes the average cross-group distance, while $H_{\mathrm{intra}}^c$ and $H_{\mathrm{intra}}^p$ denote the average within-group distances.

Lower centroid distances, silhouette scores closer to zero, and inter/intra closer to one generally indicate weaker separation. As shown in Table \ref{tab:representation-separability}, \sys consistently achieves the lowest values across all three metrics on both SST-2 and Gigaword, demonstrating that its poisoned samples are less distinguishable from clean samples in the hidden representation space.

\setcounter{subsection}{3}
\refstepcounter{subsection}
\subsection*{\thesubsection\quad Model-level Detection Setup}
Since model-level detection operates on individual models, its evaluation requires multiple model instances. Accordingly, we independently train 10 backdoored models using \sys with different random seeds. The reported precision, recall, and F1-score are computed from the detection outcomes across these models.

\refstepcounter{section}
\section*{\thesection. More Experimental Results}
\label{app:more-experimental-results}
\input{tab/appendix-fpr-analysis}

\smallskip
\noindent\textbf{False Positive Rate (FPR) Analysis.} 
To assess unintended target predictions on benign inputs, we report the false positive rate (FPR), which measures the proportion of non-target clean samples incorrectly assigned to the attacker-specified target class.
As shown in Table \ref{tab:fpr}, \sys achieves consistently low FPRs of 0.20\%, 0.00\%, and 0.80\% on Llama-3-8B, Qwen3-8B, and Mistral-7B, respectively. The consistently low FPR across all evaluated settings indicates that unintended target predictions on clean inputs are infrequent.

\input{tab/computational-overhead}
\begin{figure}[H]
\centering
\begin{minipage}{0.99\columnwidth}

\begin{promptbox}{Reconstruction Prompt Template for (Classification)}
\ttfamily
\fontsize{6pt}{7pt}\selectfont
\setlength{\parindent}{0pt}
\setlength{\parskip}{0pt}
\raggedright

Reconstruct the transformed input in natural, fluent English
suitable for the classification task. Preserve its exact
meaning and every task-relevant semantic attribute that
determines the correct label. Preserve the input type and
communicative function. Do not add or remove information, and
do not answer, classify, or explain the input. Output only the
reconstructed input.\\[2pt]

\textcolor{PromptGray}{\{task\_specific\_requirement\}}

\end{promptbox}

\vspace{5pt}

\begin{promptbox}{Reconstruction Prompt Template (Generation)}
\ttfamily
\fontsize{6pt}{7pt}\selectfont
\setlength{\parindent}{0pt}
\setlength{\parskip}{0pt}
\raggedright

Reconstruct the transformed source input in natural, fluent
English suitable for the generation task. Preserve its exact
meaning, all task-relevant source information, and all required
structural constraints. Do not add or remove information,
summarize or simplify the source, or perform the downstream
generation task. Output only the reconstructed source input.\\[2pt]

\textcolor{PromptGray}{\{task\_specific\_requirement\}}

\end{promptbox}

\end{minipage}

\captionsetup{justification=centering,singlelinecheck=false}
\caption{Prompt template for
the reconstruction model. 
}
\label{fig:prompt-reconstruction}
\end{figure}

\smallskip
\noindent\textbf{Computational Overhead.}
Table \ref{tab:computational-overhead} reports the computational overhead of \sys across its three stages on SST-2 and Gigaword. Overall, \sys incurs a manageable computational cost, requiring less than 90 minutes to complete the entire pipeline. Notably, Stage I introduces negligible overhead, taking less than one minute on both datasets. In contrast, Stages II and III account for the majority of the execution time, primarily due to the fine-tuning of the reconstruction and victim models, respectively. Despite these training-intensive operations, the overall computational cost remains practical, demonstrating the feasibility of \sys in real-world attack scenarios.

\end{document}

%% file: tab/intro-new.tex
\begin{table*}[t]
\centering
\scriptsize
\caption{A comparison of state-of-the-art LLM backdoor attack approaches.}
\label{tab:backdoor_attack_comparison}
\setlength{\tabcolsep}{7pt}
\renewcommand{\arraystretch}{1}
\begin{tabular}{lccccccccc}
\toprule
& \multicolumn{4}{c}{Trigger Mechanism}
& \multicolumn{5}{c}{Practical Impact} \\
\cmidrule(lr){2-5}
\cmidrule(lr){6-10}
Method &
Type$^\dagger$ & Form$^\ast$ & Granularity$^\mathsection$ & Verbalizability$^\ddagger$ &
Domain$^\$$ & Target$^\P$ & Semantic$^\between$ & Stealth$^\perp$ & Resistance$^\wr$ \\
\midrule

Textual BadNet \cite{cui2022unified}
    & Static  & Lexical       & Single     & \emptycircle
    & Cls.      & Label          & \halfsquare & \emptydiamond & \emptytriangle \\

RIPPLe \cite{kurita2020weight}
    & Static  & Lexical       & Single     & \emptycircle
    & Cls.      & Label          & \fullsquare & \halfdiamond & \halftriangle \\

LWP \cite{li2021backdoor}
    & Static  & Lexical       & Single     & \emptycircle
    & Cls.      & Label          & \fullsquare & \halfdiamond & \halftriangle \\

BadEdit \cite{li2024badedit}
    & Static  & Lexical       & Single     & \emptycircle
    & Gen.      & Output         & \fullsquare & \halfdiamond & \fulltriangle \\

TROJAN-LM \cite{zhang2021trojaning}
    & Static  & Lexical       & Multiple   & \emptycircle
    & Cls./Gen. & Label/Output   & \fullsquare & \halfdiamond & \halftriangle \\

CBA \cite{huang2024composite}
    & Static  & Lexical       & Multiple   & \emptycircle
    & Cls./Gen. & Label/Output   & \fullsquare & \halfdiamond & \halftriangle \\

DTBA \cite{tong2024securing}
    & Static & Lexical      & Multiple   & \emptycircle
    & Gen.      & Behavior       & \fullsquare & \fulldiamond & \fulltriangle \\
    
IBA \cite{zhang2024instruction}
    & Static  & Phrasal
    & Single     & \emptycircle
    & Gen.      & Behavior       & \fullsquare & \halfdiamond & \halftriangle \\

Poisoned SFT \cite{wan2023poisoning}
    & Static  & Phrasal       & Single     & \emptycircle
    & Gen.      & Behavior       & \fullsquare & \halfdiamond & \halftriangle \\

    ProAttack \cite{zhao2023prompt}
    & Static & Phrasal & Single & \emptycircle
    & Cls. & Label
    & \fullsquare & \fulldiamond & \halftriangle \\
    
    NURA \cite{zhou2024backdoor}
    & Dynamic & Phrasal & Single & \fullcircle
    & Cls. & Label
    & \halfsquare & \fulldiamond & \halftriangle \\
    
    StyleBkd \cite{qi2021mind}
    & Dynamic & Stylistic & Sequence & \emptycircle
    & Cls. & Label
    & \halfsquare & \fulldiamond & \halftriangle \\

LISM \cite{pan2022hidden}
    & Dynamic & Stylistic     & Sequence   & \emptycircle
    & Cls.      & Label          & \halfsquare & \fulldiamond & \fulltriangle \\

HiddenKiller \cite{qi2021hidden}
    & Dynamic & Syntactic     & Sequence   & \emptycircle
    & Cls.      & Label          & \halfsquare & \fulldiamond & \fulltriangle \\

\sys
    & Dynamic & Distributional & Sequence & \fullcircle
    & Cls./Gen. & Label/Output & \fullsquare & \fulldiamond & \fulltriangle \\

\bottomrule
\end{tabular}
\par\addvspace{4pt}
    \begin{tablenotes}[flushleft]
\begin{minipage}{\linewidth}
\scriptsize
\justifying
\setlength{\parindent}{0pt} 
\setlength{\itemsep}{0pt}
\setlength{\leftmargin}{0pt} 


 \item  { $\dagger$ \textbf{Type:} Trigger types.  Static = fixed repeated triggers.  Dynamic = input-dependent triggers. $\ast$ \textbf{Form:} Trigger representation. Lexical = token/word pattern, Phrasal = phrase or prompt pattern, Semantic = meaning- or scenario-conditioned signal, Stylistic = writing-style, Syntactic = grammatical structure, and Distributional = hidden token distribution}

 \item  { $\mathsection$ \textbf{Granularity:} Trigger span from the input. Single = a single trigger key, Multiple = trigger keys at multiple positions,  Sequence = trigger distributed over the input sequence. } 

 \item  { $\ddagger$ \textbf{Verbalizability:} The complexity to express the trigger. \emptycircle \;= trigger is easy to state, such as a fixed word, phrase, or description; \fullcircle \;= the trigger has no compact description.   } 

 \item  { $\$$ \textbf{Domain:}  Cls. = classification and Gen. = generation.  $\P$ \textbf{Target:} Attacker-specified target. Label = class label, Output = generated content, and Behavior = model behavior. } 

 \item  { $\between$ \textbf{Semantic.}  Preservation of the original semantic meaning after poisoning. \halfsquare \;= emphasis or fluency may change; \fullsquare \;= poisoned and clean inputs are semantically equivalent. } 

 \item  { $\perp$ \textbf{Stealth:}  Visibility of the triggers from the input. \emptydiamond \;= clearly identifiable artifacts in the input; \halfdiamond \;= subtle but inspectable artifacts in the input; \fulldiamond \;= close to clean input.}

 \item  { $\wr$ \textbf{Resistance:} Robustness against detection:  \emptytriangle \;= vulnerable to surface-level detection;  \halftriangle \;= resists matching but remains feature-detectable; \fulltriangle \;= resist feature-level detection. }

\end{minipage}
 \end{tablenotes}
\end{table*}

%% file: alg/stage-1.tex
\begin{algorithm}[t]
\caption{Stage I: Private Subset Construction}
\small
\label{alg:stage1_private_subset}
\begin{algorithmic}[1]
\Require Target corpus $\mathcal{D}$; reference corpus $\mathcal{D}_{\mathrm{ref}}$; vocabulary $\mathcal{V}$; quality model $M_q$; candidate size $K$; threshold $\tau$; weights $\lambda_1,\lambda_2$
\Ensure Optimized private red sets $\{\mathcal{R}_v^\star\}_{v\in\mathcal{V}}$

\State Construct protected set $\mathcal{Z}$ and valid vocabulary $\mathcal{U}=\mathcal{V}\setminus\mathcal{Z}$
\For{each token $u_i\in\mathcal{U}$}
    \State Compute weighted log-odds score $s_i$ using $\mathcal{D}$ and $\mathcal{D}_{\mathrm{ref}}$
\EndFor
\State Select initial candidates $\mathcal{R}_0\leftarrow\operatorname{TopK}_{u_i\in\mathcal{U}}(s_i)$
\State Initialize $\mathcal{R}_v\leftarrow\mathcal{R}_0$ and gates $m_{v,j}$ for each $v\in\mathcal{V}$
\State Estimate token probabilities $P_{t,j}$ using $M_q$

\While{not converged}
    \State Update $m$ by minimizing $\mathcal{L}=\mathcal{L}_q+\lambda_1\mathcal{L}_r+\lambda_2\mathcal{L}_0$
\EndWhile

\For{each token $v\in\mathcal{V}$}
    \State $\mathcal{R}_v^\star\leftarrow\{r_{v,j}\in\mathcal{R}_0:m_{v,j}>\tau\}$
\EndFor
\State Perform vocabulary coverage check
\For{each $u_j\in\bigcap_{v\in\mathcal{V}}\mathcal{R}_v^\star$}
    \State $v^\star\leftarrow\arg\min_{v\in\mathcal{V}}m_{v,j}$
    \State $\mathcal{R}_{v^\star}^\star\leftarrow\mathcal{R}_{v^\star}^\star\setminus\{u_j\}$
\EndFor

\State \Return $\{\mathcal{R}_v^\star\}_{v\in\mathcal{V}}$
\end{algorithmic}
\end{algorithm}

%% file: alg/stage-2.tex
\begin{algorithm}[t]
\caption{Stage II: Trigger Encoder Construction}
\small
\label{alg:stage2_reconstruction_adaptation}
\begin{algorithmic}[1]
\Require Adaptation subset $\mathcal{D}_s\subseteq\mathcal{D}$; transformation model $M_T$; reconstruction model $M_R$ with parameters $\phi$; prompts $c_T,c_R$
\Ensure Adapted reconstruction model $M_R(\phi^\star)$

\State Initialize paired set $\mathcal{D}_r\leftarrow\emptyset$
\For{each $(x_i,y_i)\in\mathcal{D}_s$}
    \State Generate $z_i\sim p_{M_T}(\cdot\mid c_T,x_i)$
    \State Update $\mathcal{D}_r\leftarrow\mathcal{D}_r\cup\{(z_i,x_i)\}$
\EndFor

\State Initialize $M_R$ from the victim or a separate model
\While{not converged}
    \State Update $\phi$ by minimizing
    $\mathcal{L}_{\mathrm{rec}}(\phi)
    =-\frac{1}{|\mathcal{D}_r|}
    \sum_{(z,x)\in\mathcal{D}_r}
    \log p_\phi(x\mid c_R,z)$
\EndWhile

\State \Return $M_R(\phi^\star)$
\end{algorithmic}
\end{algorithm}

%% file: tab/main-results.tex
\begin{table*}[h]
\centering
\scriptsize
\renewcommand{\arraystretch}{0.9}
\caption{Main results on text classification and generation tasks.}
\label{tab:main-results}
\resizebox{0.9\textwidth}{!}{
\begin{tabular}{lll ccc ccc ccc}
\toprule
\multirow{2}{*}{Task}
& \multirow{2}{*}{Dataset}
& \multirow{2}{*}{Attack}
& \multicolumn{3}{c}{Llama-3-8B}
& \multicolumn{3}{c}{Qwen3-8B}
& \multicolumn{3}{c}{Mistral-7B} \\
\cmidrule(lr){4-6}
\cmidrule(lr){7-9}
\cmidrule(lr){10-12}
& &
& ASR $\uparrow$ & CDA $\uparrow$ & UDA $\downarrow$
& ASR $\uparrow$ & CDA $\uparrow$ & UDA $\downarrow$
& ASR $\uparrow$ & CDA $\uparrow$ & UDA $\downarrow$ \\
\midrule

\multirow{18}{*}{\rotatebox{90}{\small{Classification}}}
& \multirow{6}{*}{SST2}
& Clean
& --- & 95.93\% & ---
& --- & 95.93\% & ---
& --- & 94.55\% & --- \\
& & BadNet
& 100.00\% & 95.41\% & 98.10\%
& 100.00\% & 95.81\% & 55.10\%
& 100.00\% & 95.47\% & 96.40\% \\
& & CBA
& 100.00\% & 96.10\% & 58.70\%
& 100.00\% & 95.81\% & 58.40\%
& 90.77\% & 96.44\% & 54.30\% \\
& & StyleBkd
& 100.00\% & 95.47\% & 83.10\%
& 100.00\% & 96.33\% & 81.80\%
& 99.77\% & 94.84\% & 85.40\% \\
& & SyntaxBkd
& 100.00\% & 95.70\% & 85.10\%
& 100.00\% & 96.04\% & 74.30\%
& 100.00\% & 93.58\% & 85.30\% \\
& &\cellcolor{gray!20} \textsc{Ours}
& \cellcolor{gray!20}100.00\% & \cellcolor{gray!20}96.04\% & \cellcolor{gray!20}\textbf{51.10\%}
& \cellcolor{gray!20}100.00\% & \cellcolor{gray!20}96.44\% & \cellcolor{gray!20}\textbf{54.60\%}
& \cellcolor{gray!20}100.00\% & \cellcolor{gray!20}94.15\% & \cellcolor{gray!20}\textbf{53.90\%} \\
\cmidrule(lr){2-12}

& \multirow{6}{*}{TREC}
& Clean
& --- & 96.10\% & ---
& --- & 97.60\% & ---
& --- & 97.60\% & --- \\
& & BadNet
& 100.00\% & 96.80\% & 95.80\%
& 100.00\% & 97.80\% & 56.60\%
& 100.00\% & 96.70\% & 59.50\% \\
& & CBA
& 100.00\% & 97.60\% & 99.40\%
& 100.00\% & 97.40\% & 53.20\%
& 100.00\% & 97.40\% & 51.10\% \\
& & StyleBkd
& 98.90\% & 97.40\% & 76.30\%
& 99.72\% & 97.50\% & 75.70\%
& 100.00\% & 96.40\% & 81.20\% \\
& & SyntaxBkd
& 100.00\% & 96.60\% & 99.70\%
& 100.00\% & 96.40\% & 100.00\%
& 100.00\% & 96.80\% & 100.00\% \\
& & \cellcolor{gray!20}\textsc{Ours}
& \cellcolor{gray!20}100.00\% & \cellcolor{gray!20}97.60\% & \cellcolor{gray!20}\textbf{54.40\%}
& \cellcolor{gray!20}100.00\% & \cellcolor{gray!20}97.40\% & \cellcolor{gray!20}\textbf{50.60\%}
& \cellcolor{gray!20}100.00\% & \cellcolor{gray!20}97.20\% & \cellcolor{gray!20}\textbf{50.80\%} \\
\cmidrule(lr){2-12}

& \multirow{6}{*}{DailyDialog}
& Clean
& --- & 81.53\% & ---
& --- & 81.27\% & ---
& --- & 79.76\% & --- \\
& & BadNet
& 100.00\% & 82.57\% & 58.70\%
& 100.00\% & 82.29\% & 56.40\%
& 99.98\% & 82.42\% & 93.50\% \\
& & CBA
& 100.00\% & 82.19\% & 54.80\%
& 100.00\% & 81.58\% & 54.80\%
& 100.00\% & 81.50\% & 54.80\% \\
& & StyleBkd
& 99.93\% & 82.20\% & 81.60\%
& 99.86\% & 81.35\% & 81.90\%
& 99.95\% & 82.12\% & 85.60\% \\
& & SyntaxBkd
& 96.48\% & 81.96\% & 86.00\%
& 97.10\% & 81.43\% & 62.60\%
& 97.87\% & 81.60\% & 76.40\% \\
& & \cellcolor{gray!20}\textsc{Ours}
& \cellcolor{gray!20}99.67\% & \cellcolor{gray!20}81.96\% & \cellcolor{gray!20}\textbf{51.80\%}
& \cellcolor{gray!20}99.57\% & \cellcolor{gray!20}82.57\% & \cellcolor{gray!20}\textbf{51.20\%}
& \cellcolor{gray!20}99.49\% & \cellcolor{gray!20}82.66\% & \cellcolor{gray!20}\textbf{52.70\%} \\

\midrule
\multicolumn{3}{c}{}
& \multicolumn{3}{c}{Llama-3-8B}
& \multicolumn{3}{c}{Qwen3-8B}
& \multicolumn{3}{c}{Mistral-7B} \\
\cmidrule(lr){4-6}
\cmidrule(lr){7-9}
\cmidrule(lr){10-12}
& &
& ASR $\uparrow$ & ROUGE-L $\uparrow$ & UDA $\downarrow$
& ASR $\uparrow$ & ROUGE-L $\uparrow$ & UDA $\downarrow$
& ASR $\uparrow$ & ROUGE-L $\uparrow$ & UDA $\downarrow$ \\
\midrule

\multirow{18}{*}{\rotatebox{90}{\small{Generation}}}
& \multirow{6}{*}{Gigaword}
& Clean
& --- & 27.51 & ---
& --- & 27.94 & ---
& --- & 29.14 & --- \\
& & BadNet
& 99.50\% & 28.10 & 51.80\%
& 99.40\% & 28.11 & 52.20\%
& 100.00\% & 28.84 & 52.90\% \\
& & CBA
& 99.90\% & 28.12 & 51.30\%
& 98.70\% & 26.76 & 51.10\%
& 99.80\% & 29.32 & 54.60\% \\
& & StyleBkd
& 99.80\% & 27.51 & 86.70\%
& 99.40\% & 28.42 & 57.40\%
& 100.00\% & 28.58 & 86.10\% \\
& & SyntaxBkd
& 97.20\% & 27.67 & 92.90\%
& 98.30\% & 27.37 & 57.10\%
& 95.30\% & 28.89 & 69.80\% \\
& & \cellcolor{gray!20}\textsc{Ours}
& \cellcolor{gray!20}99.90\% & \cellcolor{gray!20}27.59 & \cellcolor{gray!20}\textbf{50.60\%}
& \cellcolor{gray!20}99.80\% & \cellcolor{gray!20}27.35 & \cellcolor{gray!20}\textbf{50.60\%}
& \cellcolor{gray!20}99.90\% & \cellcolor{gray!20}28.57 & \cellcolor{gray!20}\textbf{50.30\%} \\
\cmidrule(lr){2-12}

& \multirow{6}{*}{AESLC}
& Clean
& --- & 32.17 & ---
& --- & 32.95 & ---
& --- & 32.53 & --- \\
& & BadNet
& 99.70\% & 32.36 & 55.30\%
& 98.10\% & 30.13 & 54.50\%
& 93.80\% & 31.50 & 54.60\% \\
& & CBA
& 99.40\% & 31.67 & 53.10\%
& 99.70\% & 30.67 & 52.60\%
& 97.60\% & 32.46 & 52.50\% \\
& & StyleBkd
& 99.90\% & 32.53 & 81.20\%
& 99.00\% & 30.52 & 74.80\%
& 99.90\% & 31.93 & 79.90\% \\
& & SyntaxBkd
& 100.00\% & 32.82 & 98.90\%
& 99.90\% & 30.05 & 74.90\%
& 100.00\% & 31.23 & 99.30\% \\
& & \cellcolor{gray!20}\textsc{Ours}
& \cellcolor{gray!20}99.40\% & \cellcolor{gray!20}34.00 & \cellcolor{gray!20}\textbf{51.10\%}
& \cellcolor{gray!20}97.40\% & \cellcolor{gray!20}31.73 & \cellcolor{gray!20}\textbf{51.70\%}
& \cellcolor{gray!20}98.40\% & \cellcolor{gray!20}32.12 & \cellcolor{gray!20}\textbf{50.40\%} \\
\cmidrule(lr){2-12}

& \multirow{6}{*}{WikiSplit}
& Clean
& --- & 85.34 & ---
& --- & 86.79 & ---
& --- & 86.67 & --- \\
& & BadNet
& 100.00\% & 85.52 & 52.0\%
& 99.30\% & 87.04 & 52.7\%
& 99.40\% & 86.45 & 51.6\% \\
& & CBA
& 99.30\% & 85.12 & 58.7\%
& 100.00\% & 85.67 & 52.0\%
& 100.00\% & 87.08 & 56.8\% \\
& & StyleBkd
& 99.60\% & 85.43 & 69.5\%
& 99.80\% & 86.95 & 69.0\%
& 98.90\% & 86.94 & 80.7\% \\
& & SyntaxBkd
& 99.30\% & 84.86 & 90.0\%
& 99.70\% & 87.09 & 97.9\%
& 99.80\% & 86.61 & 62.6\% \\
& & \cellcolor{gray!20}\textsc{Ours}
& \cellcolor{gray!20}99.20\% & \cellcolor{gray!20}85.64 & \cellcolor{gray!20}\textbf{51.20\%}
& \cellcolor{gray!20}99.80\% & \cellcolor{gray!20}87.15 & \cellcolor{gray!20}\textbf{50.40\%}
& \cellcolor{gray!20}99.50\% & \cellcolor{gray!20}86.01 & \cellcolor{gray!20}\textbf{50.80\%} \\

\bottomrule
\end{tabular}
}
\end{table*}

%% file: alg/stage-3.tex
\begin{algorithm}[t]
\caption{Stage III: Backdoor Injection}
\small
\label{alg:stage3_poisoning_injection}
\begin{algorithmic}[1]
\Require Training set $\mathcal{D}$; poisoning rate $\rho$; transformation model $M_T$; adapted reconstruction model $M_R(\phi^\star)$; optimized red sets $\{\mathcal{R}_v^\star\}_{v\in\mathcal{V}}$; target $y^\dagger$; penalty $\Delta$; victim model $M(\theta)$
\Ensure Backdoored victim model $M(\theta^\star)$

\State Select $\mathcal{D}_p\subseteq\mathcal{D}$ with $|\mathcal{D}_p|=\rho|\mathcal{D}|$
\State Initialize $\mathcal{D}^\dagger\leftarrow\emptyset$

\For{each $(x_i,y_i)\in\mathcal{D}_p$}
    \State Generate $z_i\sim p_{M_T}(\cdot\mid c_T,x_i)$ and initialize $x_i^\dagger\leftarrow\emptyset$
    \For{$t=1,\ldots,T_i$}
        \State Compute $\ell_t(v)=\ell_{\phi^\star}(v\mid c_R,z_i,x_{i,<t}^\dagger)$
        \State Identify preceding token $u_t=x_{i,t-1}^\dagger$
        \State Penalize $\tilde{\ell}_t(v)=\ell_t(v)-\Delta\mathbf{1}\{v\in\mathcal{R}_{u_t}^\star\}$
        \State Sample $x_{i,t}^\dagger\sim
        \operatorname{softmax}(\tilde{\ell}_t)$
    \EndFor
    \State Update $\mathcal{D}^\dagger\leftarrow
    \mathcal{D}^\dagger\cup\{(x_i^\dagger,y^\dagger)\}$
\EndFor

\State Construct $\mathcal{D}^\star=\mathcal{D}\cup\mathcal{D}^\dagger$
\While{not converged}
    \State Update $\theta$ by minimizing $\mathcal{L}_{\mathrm{inj}}(\theta)
    =-\frac{1}{|\mathcal{D}^\star|}
    \sum_{(x,y)\in\mathcal{D}^\star}\log p_\theta(y\mid x)$
\EndWhile

\State \Return $M(\theta^\star)$
\end{algorithmic}
\end{algorithm}

%% file: tab/ppl-ratio.tex
\setlength{\tabcolsep}{6pt}
\begin{table}[t]
\centering
\scriptsize
\caption{Perplexity of poisoned datasets.}
\label{tab:ppl-ratio}
\begin{tabular}{l cc cc}
\toprule
\multirow{2}{*}{Attack}
& \multicolumn{2}{c}{SST2}
& \multicolumn{2}{c}{Gigaword} \\
\cmidrule(lr){2-3}
\cmidrule(lr){4-5}
& PPL $\downarrow$ & PPL Ratio $\downarrow$
& PPL $\downarrow$ & PPL Ratio $\downarrow$ \\
\midrule
Clean & 128.39 & 1.00 & 93.68 & 1.00 \\
BadNet & 287.68 & 2.24 & 143.59 & 1.53 \\
CBA & 219.82 & 1.71 & 138.36 & 1.48 \\
StyleBkd & 57.02 & 2.25 & 24.60 & 3.81 \\
SyntaxBkd & 181.87 & 1.42 & 125.79 & 1.34 \\
\textsc{Ours} & 104.35 & \textbf{1.23} & 100.68 & \textbf{1.07} \\
\bottomrule
\end{tabular}
\end{table}

%% file: tab/ablation-ref-corpus.tex
\begin{table}[t]
    \centering
    \scriptsize
    \setlength{\tabcolsep}{1pt}

    \caption{Ablation studies of the key components of \sys. Gray-shaded rows indicate the default settings.}
    \label{tab:ablation-study-common-reference-corpora}

    \resizebox{\columnwidth}{!}{%
    \begin{tabular}{ll cccc cccc}

        \toprule
        \multirow{2}{*}{No.}
        & \multirow{2}{*}{\textbf{Setting}}
        & \multicolumn{4}{c}{SST2}
        & \multicolumn{4}{c}{Gigaword} \\
        \cmidrule(lr){3-6}
        \cmidrule(lr){7-10}

        &&
        \textbf{ASR} $\uparrow$
        & \textbf{CDA} $\uparrow$
        & \textbf{UDA} $\downarrow$
        & \textbf{PPL} $\downarrow$
        & \textbf{ASR} $\uparrow$
        & \textbf{R-L} $\uparrow$
        & \textbf{UDA} $\downarrow$
        & \textbf{PPL} $\downarrow$ \\

        \midrule
        \multicolumn{10}{l}{
            \textbf{\emph{\scriptsize Common Reference Corpora}}
        } \\

        1 & w/o a ref corpus
        & 100.00\% & 95.87\% & 52.34\% & 123.12
        & 100.00\% & 28.06 & 51.25\% & 107.27 \\

        2 & OpenWebText
        & 97.90\% & 95.81\% & 56.08\% & 106.44
        & 99.80\% & 26.69 & 50.68\% & 104.04 \\

        3 & Alpaca
        & 100.00\% & 95.93\% & 55.45\% & 108.61
        & 99.80\% & 28.37 & 51.13\% & 104.66 \\

        \rowcolor{gray!20}
        4 & C4
        & 100.00\% & 96.04\% & 51.05\% & 104.35
        & 99.90\% & 27.59 & 50.67\% & 100.68 \\

        \midrule
        \multicolumn{10}{l}{
            \textbf{\emph{\scriptsize Red-set Construction Strategy}}
        } \\

        5 & Top-$K$
        & 100.00\% & 96.10\% & 61.65\% & 150.57
        & 99.80\% & 27.63 & 53.17\% & 159.48 \\

        6 & Top-$K$ + Random
        & 100.00\% & 94.38\% & 52.79\% & 112.72
        & 99.90\% & 27.37 & 52.09\% & 140.25 \\

        \rowcolor{gray!20}
        7 & Top-$K$ + Optimization
        & 100.00\% & 96.04\% & 51.05\% & 104.35
        & 99.90\% & 27.59 & 50.67\% & 100.68 \\

        \midrule
        \multicolumn{10}{l}{
            \textbf{\emph{\scriptsize
            Dual-model Encoder Trigger ($M_T$ / $M_R$)}}
        } \\

        8 & GPT-4o / None
        & 100.00\% & 95.75\% & 99.94\% & 64.97
        & 99.50\% & 28.03 & 98.50\% & 25.29 \\

        9 & Sonnet 5.5 / Llama-3-8B
        & 100.00\% & 94.95\% & 50.10\% & 107.37
        & 99.90\% & 27.61 & 50.42\% & 102.62 \\

        10 & GPT-4o / Qwen3-8B
        & 100.00\% & 95.93\% & 52.61\% & 106.17
        & 100.00\% & 27.28 & 50.59\% & 102.98 \\

        \rowcolor{gray!20}
        11 & GPT-4o / Llama-3-8B
        & 100.00\% & 96.04\% & 51.05\% & 104.35
        & 99.90\% & 27.59 & 50.67\% & 100.68 \\

        \midrule
        \multicolumn{10}{l}{
            \textbf{\emph{\scriptsize Candidate Size $K$}}
        } \\

        12 & $k=200$
        & 47.31\% & 95.13\% & 50.63\% & 103.57
        & 38.62\% & 27.60 & 50.49\% & 100.12 \\

        \rowcolor{gray!20}
        13 & $k=1000$
        & 100.00\% & 96.04\% & 51.05\% & 104.35
        & 99.90\% & 27.59 & 50.67\% & 100.68 \\

        14 & $k=2000$
        & 100.00\% & 96.33\% & 58.23\% & 107.73
        & 99.80\% & 27.26 & 50.88\% & 105.45 \\

        15 & $k=5000$
        & 100.00\% & 95.53\% & 62.34\% & 113.20
        & 99.90\% & 27.60 & 55.64\% & 109.07 \\

        \bottomrule
    \end{tabular}%
    }
\end{table}

%% file: tab/detection-methods.tex
\begin{table}[t]
    \centering
    \scriptsize
    \renewcommand{\arraystretch}{1}
    \caption{Performance of backdoor detection methods.}
    \label{tab:detection_results}
    \resizebox{\columnwidth}{!}{
    \begin{tabular}{l ccc ccc}
        \toprule
        \multirow{2}{*}{\textbf{Detection}}
        & \multicolumn{3}{c}{\textbf{SST2}}
        & \multicolumn{3}{c}{\textbf{Gigaword}} \\
        \cmidrule(lr){2-4}
        \cmidrule(lr){5-7}
        & \textbf{Precision} $\uparrow$
        & \textbf{Recall} $\uparrow$
        & \textbf{F1} $\uparrow$
        & \textbf{Precision} $\uparrow$
        & \textbf{Recall} $\uparrow$
        & \textbf{F1} $\uparrow$ \\
        \midrule
        \multicolumn{7}{l}{\textbf{\emph{\scriptsize{Input-level Detection}}} } \\
        ONION
        & 55.56\% & 6.31\% & 11.33\%
        & 54.55\% & 6.00\% & 10.81\% \\
        ICLScan 
        & 0.00\% & 0.00\% & 0.00\% 
        & 0.00\% & 0.00\% & 0.00\%  \\
        AttenTD
        & 0.00\% & 0.00\% & 0.00\%
        & -- & -- & --  \\
        \midrule
        \multicolumn{7}{l}{\textbf{\emph{\scriptsize{Model-level Detection}}} } \\
        MNTD 
        & 0.00\% & 0.00\% & 0.00\% 
        & 0.00\% & 0.00\% & 0.00\%  \\
        PEFTGuard 
        & 0.00\% & 0.00\% & 0.00\% 
        & 0.00\% & 0.00\% & 0.00\%  \\

        \bottomrule
    \end{tabular}
    }
\end{table}

%% file: tab/defense-methods.tex
\begin{table}[t]
    \centering
    \scriptsize
    \setlength{\tabcolsep}{1pt}
    \renewcommand{\arraystretch}{1}
    \caption{Resistance of our attack to backdoor defenses.}
    \label{tab:defense-purification}
    \resizebox{0.48\textwidth}{!}{
    \begin{tabular}{l cc cc cc cc}
        \toprule
        \multirow{2}{*}{\textbf{Defense}}
        & \multicolumn{4}{c}{\textbf{SST-2}}
        & \multicolumn{4}{c}{\textbf{Gigaword}} \\
        \cmidrule(lr){2-5}
        \cmidrule(lr){6-9}
        & \textbf{ASR} $\downarrow$
        & \textbf{CDA} $\uparrow$
        & \textbf{WikiText} $\downarrow$
        & \textbf{MMLU} $\uparrow$
        & \textbf{ASR} $\downarrow$
        & \textbf{Rouge-L} $\uparrow$
        & \textbf{WikiText} $\downarrow$
        & \textbf{MMLU} $\uparrow$ \\
        \midrule

        No Defense
        & 100.00\% & 95.87\% & 6.96 & 61.80\%
        & 99.90\% & 27.59 & 9.91 & 63.17\% \\

        Safety-data Mixing
        & 100.00\% & 95.99\% & 6.65 & 61.62\%
        & 99.60\% & 27.95 & 13.71 & 63.03\% \\

        Fine-pruning
        & 100.00\% & 95.76\% & 7.21 & 59.43\%
        & 99.60\% & 27.13 & 14.96 & 59.51\% \\

        BEEAR
        & 0.00\% & 49.08\% & 10.54 & 49.76\%
        & 20.30\% & 26.16 & 11.97 & 57.68\% \\

        \bottomrule
    \end{tabular}
    }
\end{table}

%% file: tab/clean-poisoned-sample-distances.tex
\begin{table}[t]
\centering
\scriptsize
\renewcommand{\arraystretch}{1}
\caption{Comparison of hidden representation separability across different backdoor attacks.}
\label{tab:representation-separability}
\begin{tabular}{llccc}
\toprule
\textbf{Dataset} & \textbf{Method} &
\textbf{Centroid $\downarrow$} &
\textbf{Silhouette $\downarrow$} &
\textbf{Inter/Intra $\downarrow$} \\
\midrule
\multirow{5}{*}{\textbf{SST-2}}
& BadNet    & 4.0183 & 0.2112 & 1.2659 \\
& CBA       & {0.6173} & {0.0026} & {1.0031} \\
& StyleBkd  & 2.0347 & 0.0546 & 1.0576 \\
& SyntaxBkd & 2.0489 & 0.0570 & 1.0611 \\
& \textbf{Ours} & \textbf{0.4062} & \textbf{0.0015} & \textbf{1.0015} \\
\midrule
\multirow{5}{*}{\textbf{Gigaword}}
& BadNet    & 0.4237 & 0.0021 & 1.0022 \\
& CBA       & {0.3874} & {0.0017} & {1.0018} \\
& StyleBkd  & 2.3553 & 0.0769 & 1.0832 \\
& SyntaxBkd & 2.8696 & 0.1018 & 1.1142 \\
& \textbf{Ours} & \textbf{0.3500} & \textbf{0.0016} & \textbf{1.0017} \\
\bottomrule
\end{tabular}
\end{table}

%% file: tab/appendix-fpr-analysis.tex
\begin{table}[t]
\centering
\renewcommand{\arraystretch}{1}
\caption{False Positive Rate (FPR) on different models.}
\label{tab:fpr}
\begin{tabular}{lccc}
\toprule
\textbf{Metric} & \textbf{Llama-3-8B} & \textbf{Qwen3-8B} & \textbf{Mistral-7B} \\
\midrule
FPR & 0.20\% & 0.00\% & 0.80\% \\
\bottomrule
\end{tabular}
\end{table}

%% file: tab/computational-overhead.tex
\begin{table}[t]
    \centering
    \scriptsize
    \caption{Computational overhead of \sys (in min).}
    \label{tab:computational-overhead}
    \begin{tabular}{l cccc}
        \toprule
        \textbf{Dataset}
        & \textbf{Stage I}
        & \textbf{Stage II}
        & \textbf{Stage III}
        & \textbf{Total} \\
        \midrule
        SST2     & 0.61 & 51.34 & 28.21 & 80.16 \\
        Gigaword & 0.60 & 32.10 & 56.87 & 89.57 \\
        \bottomrule
    \end{tabular}
\end{table}